\documentclass[11pt]{article}
\usepackage[preprint]{acl}
\usepackage{times}
\usepackage{latexsym}
\usepackage[T1]{fontenc}
\usepackage[utf8]{inputenc}
\usepackage{microtype}
\usepackage{inconsolata}
\usepackage{graphicx}
\usepackage{booktabs}
\usepackage{tabularx}
\usepackage{amsmath}
\usepackage{xcolor}
\usepackage{enumitem}
\usepackage{float}
\usepackage{listings}
\graphicspath{{figs/}}
\newcolumntype{Y}{>{\raggedright\arraybackslash}X}
\newcommand{\find}[1]{\textbf{#1}}

\title{Do AI Reviewers Ask for More?\\ Experiment Requests and Reviewer Follow-Up in Peer Review}

\author{Zijun Zhang$^{1}$ \quad Yupei Yang$^{2}$ \quad Yifan Ma$^{1}$ \quad Shikui Tu$^{2}$\thanks{Corresponding author.} \\
  $^{1}$Henan Agricultural University \quad $^{2}$Shanghai Jiao Tong University \\
  \texttt{ping@henau.edu.cn, tushikui@sjtu.edu.cn}}

\begin{document}
\maketitle

\begin{abstract}
Reviews generated by large language models (LLMs) are increasingly common: a detector labels about one fifth of reviews at the International Conference on Learning Representations (ICLR) 2026 as fully AI-generated. Experiment requests are a review's costliest demand on authors, yet few studies have measured both how many experiments AI-generated reviews request and how reviewers respond once authors run them. We pair AI-generated and human-written reviews of the same paper from ICLR 2024 to 2026. An LLM extracts each experiment request and labels the authors' response; human annotators validate samples. Across 3,000 review pairs from 2026, AI-generated reviews made 1.12 more new-experiment requests per review than human-written reviews. Among AI-edited reviews, only heavily edited ones differed significantly. Four LLMs reviewing some of these papers on their own also made more requests, even under a length limit. In 2026, authors ran more experiments for AI-generated reviews, yet these reviews less often received a follow-up; in 2025, their ratings rose less often after requested experiments were run (27\% versus 38\%). Overall, AI-generated reviews asked for more experiments, yet the experiments authors ran for them were less often followed up. Policies on LLM use may therefore need to cover the stages after the rebuttal.
\end{abstract}

\section{Introduction}
\label{sec:intro}

\begin{figure}[t]
\centering
\includegraphics[width=\columnwidth]{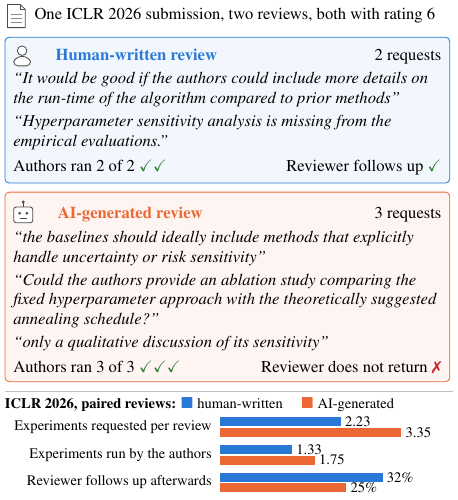}
\caption{A human-written review and an AI-generated review of one ICLR 2026 submission. The AI-generated review requests more experiments. The authors run the experiments requested by both reviews, and only the reviewer who submitted the human-written review returns to follow up. The bottom panel shows the same pattern across the paired reviews. Appendix~\ref{app:examples} gives more examples.}
\label{fig:example}
\end{figure}

Large language models (LLMs) have entered peer review. As submissions to machine learning conferences rise every year and the load on reviewers grows with them, some reviewers have begun to use LLMs to draft their reviews or even to generate them in full. This use is already widespread: \citet{liang2024monitoring} estimate that between 6.5\% and 16.9\% of the review text at four conferences, including the International Conference on Learning Representations (ICLR) 2024, was substantially modified or generated by LLMs, and in the labels that Pangram released for all ICLR 2026 reviews, the EditLens detector \citep{thai2025editlens} marks 21\% as fully AI-generated \citep{emi2025pangram,pangram2025iclrdata}. In response, conferences have introduced policies ranging from requiring disclosure to restricting fully generated reviews \citep{iclr2025llmpolicy,arr2026reviewerguidelines}.

Of all the comments in a review, experiment requests make the most concrete and costly demands on authors: one more dataset, one more baseline, one more set of ablations. The rebuttal period usually lasts only one to two weeks, and each such request costs compute, data, and labor. Authors accept this cost because they expect the reviewer to reassess the paper after seeing the new results. If AI-generated reviews routinely list more experiment requests, the added cost falls on the authors. If the reviewers who submitted these reviews do not return after the rebuttal, the authors' effort receives no response from the review process.

Prior work has estimated how many reviews are written by AI and evaluated how to detect them \citep{liang2024monitoring,saha2026policies}, and has characterized the ratings and content of AI-generated reviews: for example, they give higher ratings \citep{latona2024lottery}, discuss reproducibility and scalability more often \citep{abdulhai2026distort}, and suggest additional experiments more often \citep{fichtl2026aipeer}. However, studies of review content either prompt models to generate reviews and compare them with human-written ones or examine only the review text, so they do not observe what happens after a request reaches the authors. Concurrent work measures the length of author responses and how often reviewers reply \citep{schindler2026towards}. Therefore, few studies have jointly measured how many experiment requests AI-generated reviews make in the actual review process, how the authors respond, and what reviewers and area chairs (ACs) do afterward.

To fill this gap, we trace experiment requests through the whole review process (Figure~\ref{fig:example}), using all the reviews, author responses, discussions, and meta-reviews that ICLR made public for 2024, 2025, and 2026. Within each paper, we compare reviews that a detector labels as fully AI-generated with reviews that it labels as fully human-written, which holds the paper's quality, research area, and authors fixed. An LLM extracts each experiment request from sampled review pairs and labels its category, its cost, and how the authors responded, for example by running the experiment, declining it with an argument, or not addressing it; three annotators validate samples of these labels. Rating increases and reviewer follow-up after the author response come directly from public records. Because this pairing holds the paper but not the reviewer fixed, we also prompt LLMs to review a subset of these papers and compare their reviews with the human-written reviews of the same papers.

We summarize our findings in four points. (1) AI-generated reviews made more experiment requests than the human-written reviews of the same papers, and among AI-edited reviews the difference was significant only for heavily edited ones. (2) In 2026, authors ran more experiments for AI-generated reviews. (3) After the author response, however, the reviewers who submitted AI-generated reviews followed up less often and, in the two years with post-rebuttal ratings, raised their ratings less often, including when the authors had run requested experiments. (4) When LLMs reviewed a subset of these papers with the review form, their reviews also made more experiment requests than the human-written reviews, and the difference narrowed but remained when the prompt limited the review's length or added an instruction adapted from the ICLR 2027 reviewer guidelines \citep{iclr2026reviewerguidelines2027}. To our knowledge, this study provides the first measurement in the actual review process that links the requests of AI-generated reviews to their consequences in the rebuttal period.

\section{Paired Reviews from ICLR 2024--2026}
\label{sec:data}

Tracing experiment requests until they are answered requires the complete records of each submission (Section~\ref{sec:records}) and the AI label of each review, from which we form review pairs (Section~\ref{sec:pairing}).

\subsection{Collecting ICLR Review Records}
\label{sec:records}

For every submission, including rejected and withdrawn papers, ICLR publishes on OpenReview \citep{openreview} the complete discussion thread: the reviews, the authors' responses to each reviewer, the reviewers' comments during the discussion period, the meta-review, and the decision. In contrast, the Conference on Neural Information Processing Systems (NeurIPS) and the International Conference on Machine Learning (ICML) publish reviews only for accepted papers and for rejected papers whose authors choose to make them public \citep{neurips2025reviewerguidelines,icml2025peerreviewfaq}. Venues of the Association for Computational Linguistics (ACL), likewise, release review data only with the consent of authors and reviewers \citep{dycke2022yesyesyes}. Because only ICLR among these venues publishes the records of all submissions, we retrieved the discussion threads of ICLR 2024, 2025, and 2026. For 2024 and 2025, each review's ratings before and after the rebuttal come from Paper Copilot \citep{yang2025papercopilot}. The ICLR 2026 discussion was halted because of an OpenReview security vulnerability discovered on November 27, 2025; ICLR reverted the ratings to their pre-rebuttal state and assigned a new AC to every paper \citep{iclr2025incident}. For 2026, the follow-ups therefore cover only posts made before the halt, and we analyzed rating increases with the 2024 and 2025 data.

\subsection{Labeling and Pairing the Reviews}
\label{sec:pairing}

The AI labels for ICLR 2026 come from data that Pangram released publicly \citep{emi2025pangram,pangram2025iclrdata}. Pangram used the EditLens detector \citep{thai2025editlens} to assign each of the 75,800 reviews, which cover 19,472 submissions, to one of five buckets: fully human-written, lightly, moderately, or heavily AI-edited, and fully AI-generated. Of these reviews, 15,899 (21\%) are fully AI-generated and 32,938 (43\%) are fully human-written. On simulated data, Pangram's commercial detector identifies 98.3\% of fully AI-generated reviews and misclassifies no fully human-written review \citep{saha2026policies}. Because no public labels exist for 2024 and 2025, we scored all reviews from these two years (28,028 and 46,748) with the public EditLens model \citep{pangram2025editlensmodel}, whose weights Pangram released, and took its top and bottom buckets as AI-generated and human-written, respectively. To check these labels, we compared the public model with Pangram's 2026 labels: it separated fully AI-generated from fully human-written reviews with an area under the receiver operating characteristic curve (AUC) of 0.984. Because Pangram's labels are themselves detector output, we also tested the public model on reviews of known origin: it labeled none of the 2,592 ICLR 2017 reviews \citep{kang2018peerread}, written in 2016, as AI-generated, and none of the 239 reviews that four LLMs wrote from titles and abstracts as human-written (Appendix~\ref{app:detector}). We call a review labeled as fully AI-generated an \emph{AI review} and one labeled as fully human-written a \emph{human-written review}.

Reviewers of the same paper read the same manuscript and receive responses from the same authors. We therefore kept only papers that had both an AI review and a human-written review and compared the two kinds of review within each paper. For request-by-request labeling, we randomly sampled 3,000 of the 9,071 such papers in 2026 and randomly drew one AI and one human-written review from each; from the 2,995 such papers in 2025, we sampled 1,000 pairs. To examine the degree of AI involvement, we drew three further groups of 300 pairs from 2026, in which a lightly, moderately, or heavily AI-edited review is paired with a human-written review of the same paper. The overall comparisons of follow-up and rating increases, in contrast, need no labeling and used all paired papers with author responses (Table~\ref{tab:data}).

\begin{table}[t]
\centering\small
\begin{tabularx}{\columnwidth}{@{}Yrrr@{}}
\toprule
 & 2024 & 2025 & 2026 \\
\midrule
Total reviews & 28,028 & 46,748 & 75,800 \\
AI label source & public & public & Pangram \\
Share of AI reviews & 3.0\% & 8.6\% & 21.0\% \\
Paired papers & 776 & 2,995 & 9,071 \\
Labeled pairs & -- & 1,000 & 3,000 \\
Papers, response analysis & -- & 583 & 1,896 \\
Papers, follow-up analysis & 606 & 2,218 & 6,685 \\
Pre- and post-rebuttal ratings & yes & yes & no \\
\bottomrule
\end{tabularx}
\caption{Dataset statistics by year. All AI labels come from EditLens: Pangram's released labels for 2026 and the public model's top and bottom buckets for 2024 and 2025. By the same criterion, the public model labels 12.8\% of the 2026 reviews as AI reviews, the share to compare with those of 2024 and 2025.}
\label{tab:data}
\end{table}

\section{Measuring Requests and Follow-Up}
\label{sec:method}

For each review pair, we extracted the experiment requests (Section~\ref{sec:extract}) and recorded what followed them (Section~\ref{sec:followed}); we then validated these labels and compared the two reviews (Section~\ref{sec:validation}).

\subsection{Extracting Experiment Requests}
\label{sec:extract}

We define an experiment request as a reviewer's request that the authors add empirical work or analysis. The definition covers direct requests such as ``please add a comparison with X,'' criticisms that imply a missing experiment such as ``there is no ablation of the gating module,'' and questions that ask for results. Comments on writing, notation, and citations are excluded, and a request repeated within a review is counted once.

We used Claude Sonnet 5.5 \citep{anthropic2026sonnet55} to list all the requests in each review, with a quote from the review, a category, and a cost level for each request. The ten categories are dataset or task, baseline, ablation, scale, efficiency, statistics, human evaluation, other new experiment, and two that require no new experimental runs, namely analysis of existing results and theory. We call requests in the first eight categories \emph{new-experiment requests}, and their number per review is our main measure. A request is high-cost if it requires collecting new data, conducting a human study, training a model from scratch or at a larger scale, or performing many new runs; medium-cost if it requires additional runs within the existing setup; and low-cost if it requires no new training. For cost, however, we used the labels of Gemini 4 Hydrogen \citep{deepmind2026hydrogen}, which agreed best with the human annotation (Appendix~\ref{app:human}). The labeling models could not see the reviews' AI labels, and the two kinds of review were shuffled in each batch. Appendix~\ref{app:instructions} gives the instructions.

\subsection{Recording What Followed Each Request}
\label{sec:followed}

To label the authors' response to each new-experiment request, we gave Claude Sonnet 5.5 the authors' replies to that reviewer and their general response to all reviewers. The model assigned one of eight labels: \emph{provided new results that cover the request}, \emph{provided partial new results}, \emph{promised to add later}, \emph{declined citing resources}, \emph{declined with an argument}, \emph{pointed to existing results}, \emph{resolved by clarification}, or \emph{not addressed}. Either of the first two labels indicates that the authors ran the requested experiment. Claude Opus 5.5 \citep{anthropic2026opus55} relabeled the requests labeled \emph{pointed to existing results} or \emph{resolved by clarification}, because these two labels are the most easily confused with \emph{declined with an argument}.

We measured reviewer engagement after the rebuttal directly from the platform records. For each review, we recorded whether the authors replied under it and whether the reviewer posted after the authors' first reply; we call such a post a \emph{follow-up}. For 2024 and 2025, we also recorded rating increases. Meta-reviews, in contrast, required labeling: Claude Sonnet 5.5 judged for each new-experiment request whether the AC mentioned the specific gap that the request targets (Appendix~\ref{app:meta}). General statements such as ``the experiments are insufficient'' or ``the authors addressed most of the concerns'' do not count as a mention.

\subsection{Validating Labels and Comparing Pairs}
\label{sec:validation}

Three graduate student volunteers validated the model labels in two rounds, without seeing the reviews' AI labels (Table~\ref{tab:human}). In the first round, which covered 190 items, all 87 model-extracted requests that the annotators checked were valid, and recall of the requests in the reviews was 98--99\%. Cohen's $\kappa$ between the model and the annotators' majority vote was 0.90 for whether the authors ran the experiment, and 0.86 for whether the meta-review mentioned the request. In the second round, the annotators independently annotated 150 items without seeing the model's answers. Fleiss' $\kappa$ among the three annotators was 0.86 for the three cost levels, and $\kappa$ between the Gemini 4 Hydrogen cost labels and the annotators' majority vote was 0.90. To check whether the conclusions depend on the labeling model, Gemini 4 Hydrogen independently relabeled all sampled reviews, and all conclusions were unchanged (Appendix~\ref{app:relabel}).

Unless stated otherwise, we compared the two reviews within each paper: we subtracted the human-written review's measure from the AI review's and averaged the differences over papers. We obtained 95\% confidence intervals (CIs) with a bootstrap over papers, and we call a difference significant when its CI excludes zero. Differences between proportions are given in percentage points.

\section{Results}
\label{sec:results}

We follow the new-experiment requests from the reviews that made them (Section~\ref{sec:requests}) to the author responses (Section~\ref{sec:responses}) and the reviewers' behavior after the rebuttal (Section~\ref{sec:followup}), and then ask models to write reviews of the same papers (Section~\ref{sec:models}). Appendix~\ref{app:meta} reports how often meta-reviews mentioned the requests, and Appendix~\ref{app:y2027} repeats the main analyses of Sections~\ref{sec:requests}--\ref{sec:followup} on the ICLR 2027 records available on November 22, 2026, while reviewing was still in progress.

\subsection{How Many Experiment Requests Do AI Reviews Make?}
\label{sec:requests}

\begin{figure*}[t]
\centering
\includegraphics[width=0.80\textwidth]{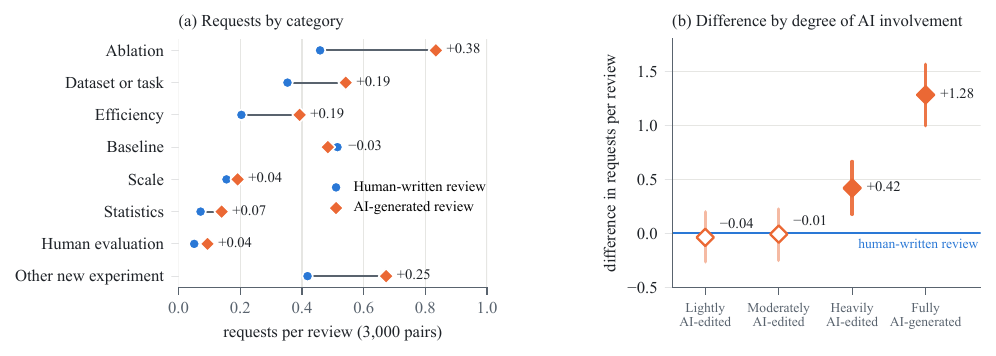}
\caption{Panel (a) shows new-experiment requests per review in each category for the 3,000 review pairs from ICLR 2026, labeled with the within-paper differences. Panel (b) shows the difference in new-experiment requests per review between reviews at each degree of AI involvement and the human-written review of the same paper (300 pairs per bucket; the fully AI-generated bucket uses 300 of the 3,000 pairs). Vertical lines in (b) are 95\% bootstrap confidence intervals, and hollow markers indicate intervals that include zero.}
\label{fig:requests}
\end{figure*}

\find{AI reviews made about one more new-experiment request per review than human-written reviews.} In the 3,000 review pairs from 2026, AI reviews made 3.35 new-experiment requests on average and human-written reviews made 2.23, a within-paper difference of 1.12 requests. The additional requests were mainly for ablations, new datasets or tasks, and efficiency measurements, whereas the two kinds of review made nearly the same number of requests for additional baselines (Figure~\ref{fig:requests}a; Appendix~\ref{app:cat}). The difference was still 0.97 after controlling for review length, confidence, and rating, and it was positive in all 21 research areas and for every final decision (Appendix~\ref{app:robust}).

\find{The additional requests appeared in heavily AI-edited and fully AI-generated reviews.} Figure~\ref{fig:requests}b compares reviews at each degree of AI involvement with the human-written review of the same paper. For lightly and moderately AI-edited reviews, the differences were close to zero ($-$0.04 and $-$0.01), whereas heavily AI-edited reviews made 0.42 more requests and fully AI-generated reviews made 1.28 more.

\find{The additional high-cost requests came mainly from the larger number of requests.} AI reviews contained 0.57 high-cost requests per review and human-written reviews 0.33, a difference of 0.23 (Appendix~\ref{app:cat}). In contrast, high-cost requests accounted for 18.7\% of new-experiment requests in AI reviews and 17.1\% in human-written reviews, a difference of only 1.6 percentage points (95\% CI [0.4, 2.7]).

\find{A smaller difference in requests was already present in 2025.} In the 1,000 review pairs from 2025, AI reviews made 0.45 more new-experiment requests than human-written reviews (2.51 versus 2.06), less than half of the 2026 difference. The difference in high-cost requests (0.20) was nevertheless close to that of 2026, because high-cost requests made up 21.5\% of new-experiment requests in AI reviews and 14.8\% in human-written reviews (Appendix~\ref{app:cat}).

\subsection{How Do Authors Respond?}
\label{sec:responses}

\begin{figure}[t]
\centering
\includegraphics[width=\columnwidth]{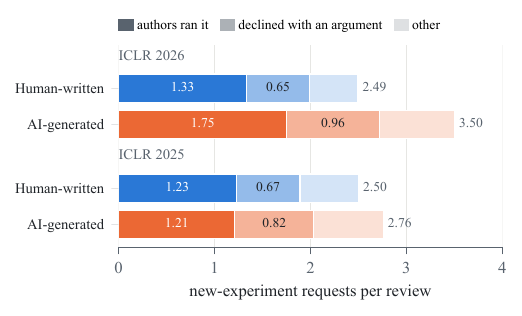}
\caption{New-experiment requests per review by how the authors responded, for papers in which both reviews made requests and both received an author response (1,896 papers in 2026 and 583 in 2025). The numbers to the right of the bars are totals.}
\label{fig:responses}
\end{figure}

\find{In 2026, authors ran more experiments for AI reviews.} In the 1,896 papers from 2026 in which both paired reviews made new-experiment requests and received an author response (Figure~\ref{fig:responses}), authors ran a slightly smaller share of the requests from AI reviews, a difference of $-$2.4 percentage points (95\% CI [$-$4.3, $-$0.5]). Because AI reviews made more requests, however, authors ran more of them, 1.75 per AI review and 1.33 per human-written review (a difference of 0.42), and declined more of them with an argument (a difference of 0.31 per review, 95\% CI [0.25, 0.37]).

\find{In 2025, authors ran about as many experiments for AI reviews as for human-written reviews.} In the 583 papers from 2025, AI reviews made only slightly more requests than human-written reviews (2.76 versus 2.50 per review; Figure~\ref{fig:responses}), and authors again ran a smaller share of the requests from AI reviews, a difference of $-$4.5 percentage points (95\% CI [$-$8.0, $-$1.0]). The difference in the number of experiments that authors ran was therefore close to zero ($-$0.01).

\subsection{Do Reviewers Return After the Rebuttal?}
\label{sec:followup}

\begin{figure*}[t]
\centering
\includegraphics[width=0.80\textwidth]{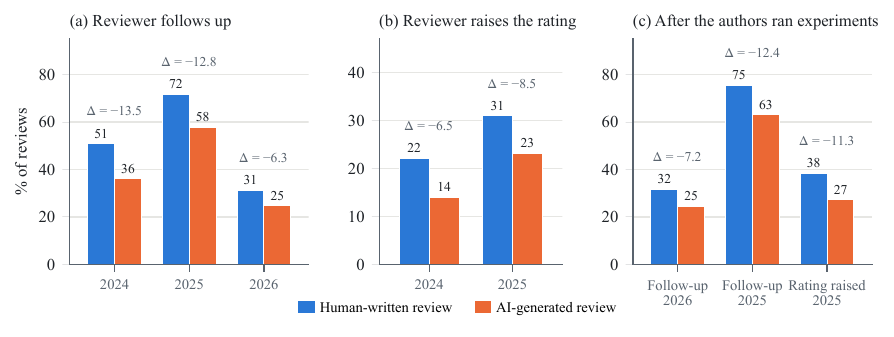}
\caption{Reviewer behavior after the author response. Panels (a) and (b) show the shares of reviews with an author response in which the reviewer followed up and raised the rating, respectively. Panel (c) shows both measures among reviews for which the authors ran at least one requested experiment. Bars pool all such reviews; $\Delta$ (percentage points) is the within-paper difference in (a) and (b) and the difference between the bars in (c).}
\label{fig:followup}
\end{figure*}

\find{After the author response, reviewers who submitted AI reviews followed up less often and raised their ratings less often.} In the 6,685 paired papers from 2026 in which both kinds of review received an author response, the follow-up rate was 6.3 percentage points lower for the AI review than for the human-written review of the same paper, and the gap was similar in papers where the two reviews gave the same rating (Appendix~\ref{app:follow}). In 2025 and 2024, when the discussion period proceeded normally, follow-ups were more common and the gap was larger: $-$12.8 and $-$13.5 percentage points (Figure~\ref{fig:followup}a). In the same two years, among reviews with an author response, the share with a rating increase after the rebuttal was 8.5 and 6.5 percentage points lower for AI reviews, respectively (Figure~\ref{fig:followup}b).

\find{Both gaps remained when the authors had run requested experiments.} Among the reviews for which the authors ran at least one requested experiment, reviewers followed up on 24.6\% of the AI reviews and 31.7\% of the human-written reviews in 2026, a difference of $-$7.2 percentage points. In 2025, the rating rose for 27\% of such AI reviews and 38\% of such human-written reviews, a difference of $-$11.3 percentage points (Figure~\ref{fig:followup}c; Appendix~\ref{app:follow}). Experiments that authors ran for AI reviews were therefore less often met with a follow-up or a rating increase.

\subsection{Do Models Ask for More When They Write the Review?}
\label{sec:models}

\begin{table}[t]
\centering\small
\resizebox{\columnwidth}{!}{\begin{tabular}{@{}lccc@{}}
\toprule
Source & Plain & Length-limited & Guideline \\
\midrule
Actual AI reviews & \multicolumn{3}{c}{+1.13\,{\scriptsize$\pm$0.18}} \\
\midrule
Gemini 3.8 Flash & +0.95\,{\scriptsize$\pm$0.14} & +0.32\,{\scriptsize$\pm$0.13} & +0.58\,{\scriptsize$\pm$0.14} \\
Gemini 4 Hydrogen & +1.44\,{\scriptsize$\pm$0.16} & +0.68\,{\scriptsize$\pm$0.14} & +1.05\,{\scriptsize$\pm$0.15} \\
Claude Sonnet 5.5 & +7.10\,{\scriptsize$\pm$0.31} & +3.37\,{\scriptsize$\pm$0.21} & +5.70\,{\scriptsize$\pm$0.26} \\
Claude Opus 5.5 & +6.46\,{\scriptsize$\pm$0.45} & +2.40\,{\scriptsize$\pm$0.35} & +3.53\,{\scriptsize$\pm$0.38} \\
\bottomrule
\end{tabular}}
\caption{New-experiment requests in the model-written review minus those in the human-written review of the same paper. The plain prompt contains only the review form, the length-limited prompt adds a limit of about 400 words in total, and the guideline prompt adds two sentences adapted from the ICLR 2027 reviewer guidelines. The first row reports the AI reviews that the same papers received in the actual review process. Each Gemini model covers 701--703 papers, Claude Sonnet 5.5 covers 299, and Claude Opus 5.5 covers 116--117. $\pm$ denotes the half-width of the 95\% bootstrap confidence interval over papers.}
\label{tab:ctrl}
\end{table}

\find{We asked models to write reviews of the same papers.} The comparisons above held the paper fixed but not the reviewer. To separate the model from the person who uses it, we gave the papers directly to the models. Of the papers in the 3,000 review pairs from 2026, 703 had an arXiv version posted around the submission deadline and before the reviews were released. We provided the full text of this version, together with the ICLR 2026 review form, to Gemini 3.8 Flash \citep{deepmind2026flash38}, Gemini 4 Hydrogen \citep{deepmind2026hydrogen}, Claude Sonnet 5.5 \citep{anthropic2026sonnet55}, and Claude Opus 5.5 \citep{anthropic2026opus55}. The prompt varied by condition: the form alone (plain), the form followed by a limit of about 400 words in total (length-limited), or the form followed by two sentences adapted from the ICLR 2027 reviewer guidelines (guideline). Appendix~\ref{app:models} describes two further conditions and gives the prompts. The model-written reviews were labeled as described in Section~\ref{sec:extract}, as were the human-written reviews and AI reviews that these papers received in the actual review process, with the source of each review hidden. This section reports the labels from Gemini 4 Hydrogen; the labels from Claude Sonnet 5.5 are in Appendix~\ref{app:models}.

\find{Reviews that models wrote from the form made more new-experiment requests than the human-written review of the same paper.} In the plain condition, reviews by Gemini 3.8 Flash and Gemini 4 Hydrogen made 0.95 and 1.44 more requests per review, and the AI reviews that these 703 papers received in the actual review process made 1.13 more (Table~\ref{tab:ctrl}). The two Claude models made 7.10 and 6.46 more requests in reviews of about 2,250 words, five times the length of the human-written reviews (435 words). The difference thus appeared with the same form and paper and with no reviewer involved, and for the two Gemini models its size was comparable to that observed in Section~\ref{sec:requests}. On 100 ICLR 2027 submissions whose reviews were released after the knowledge cutoff of the two Gemini models, these models gave similar differences of 0.86 and 1.40 (Appendix~\ref{app:models-cutoff}).

\find{Under a length limit, the models still made more requests.} In the length-limited condition, reviews by Gemini 3.8 Flash and Gemini 4 Hydrogen averaged 401 and 426 words, comparable to the human-written reviews, and their additional requests fell to 0.32 and 0.68 (Table~\ref{tab:ctrl}). The reviews of the two Claude models remained longer, at 645 and 549 words, and still made more requests. The limit removed more than half of each model's additional requests, and for the two Gemini models the remaining difference persisted at comparable length.

\find{The guideline sentences reduced the requests without removing the difference.} The ICLR 2027 reviewer guidelines ask reviewers to discuss only points likely to influence the acceptance decision. They state that pointing out typos or suggesting peripheral citations and supplementary experiments only adds to everyone's workload \citep{iclr2026reviewerguidelines2027}. Because this passage was written for human reviewers, we rewrote it as two sentences and placed them after the form in the models' prompt (Appendix~\ref{app:models}). Relative to the plain condition, Gemini 3.8 Flash and Gemini 4 Hydrogen made 0.38 and 0.39 fewer requests per review, and Claude Sonnet 5.5 and Claude Opus 5.5 made 1.40 and 2.91 fewer (Table~\ref{tab:ctrlinterv}). When these sentences were added, all four models still made more requests than the human-written reviews (Guideline column of Table~\ref{tab:ctrl}).

\section{Discussion}
\label{sec:discussion}

\find{AI reviews requested more experiments, and their reviewers followed up less often.} Together, the results of Sections~\ref{sec:requests}--\ref{sec:followup} describe an asymmetry. In 2026, an AI review made about one more new-experiment request than the human-written review of the same paper, and the authors ran more experiments for it. Reviews that models wrote directly from the review form also made more requests (Section~\ref{sec:models}), so the additional requests appeared even without a reviewer. After the authors had run requested experiments, however, the reviewers who submitted AI reviews followed up less often in 2026 and raised their ratings less often in 2025. The design of the rebuttal period assumes that reviewers make requests, authors respond, and reviewers reassess, and for AI reviews the last step of this loop was more often missing.

\find{The difference in requests begins between moderately and heavily AI-edited reviews.} The results by bucket show that reviews labeled lightly or moderately AI-edited did not differ significantly from human-written reviews in the number of requests, whereas heavily AI-edited and fully AI-generated reviews made more. This pattern is consistent with policies that distinguish LLM-assisted writing from fully generated reviews.

\find{Implications for conference organizers.} Policies on LLM use currently focus on the stage before a review is submitted, whereas our results suggest that the stages after the rebuttal also need attention, for example by requiring reviewers to acknowledge the author response. Reviewer engagement in these stages is directly available from platform records, so conferences can remind the reviewer, or alert the AC, when the authors have run the experiments that a reviewer requested and no follow-up has been posted. At the decision stage, ACs who weigh unmet experiment requests can consider how many requests the review made, because AI reviews list more requests and more of them were left unmet (Figure~\ref{fig:responses}).

\section{Related Work}
\label{sec:related}

\find{LLM use in peer review.} The lower follow-up rate for AI reviews (Section~\ref{sec:followup}) is consistent with \citet{liang2024monitoring}, who estimate, at the corpus level, the share of review text modified by LLMs at several machine learning conferences and observe a higher share for reviewers who respond less to rebuttals. Later work uses similar estimation methods to identify LLM-assisted reviews \citep{wu2026impact,sharma2026llmsfavor} and reports that such reviews give higher ratings \citep{latona2024lottery,sharma2026llmsfavor} and agree slightly less with the final decisions \citep{sharma2026llmsfavor}. \citet{saha2026policies} evaluate existing detectors and note that some human-written reviews polished by LLMs are labeled as AI-generated. A randomized experiment at ICML 2026 compares a permissive LLM policy with a conservative one \citep{kim2026icml}. These studies focus on prevalence, ratings, and decisions, whereas we focus on the specific requests that reviews make of authors and on what happens afterward.

\find{What AI-generated reviews contain.} One line of work prompts models to generate reviews of papers and compares them with human-written reviews \citep{fichtl2026aipeer,camelo2026closely,hou2026converge,du2024llms,shin2025mind,baumann2026stop}. Among these studies, \citet{fichtl2026aipeer} find that model-generated reviews more often suggest additional experiments and analyses, and \citet{baumann2026stop}, who study reviews of ICLR 2026 submissions, report excessive agreement among AI reviewers. A second line analyzes reviews that were actually submitted: \citet{abdulhai2026distort}, like us, use Pangram's ICLR 2026 labels and within-paper pairing, and compare the categories of strengths and weaknesses that reviews mention. In concurrent work on the same labels, \citet{schindler2026towards} interview ICLR 2026 attendees, who describe LLM-generated reviews as asking for many extra experiments, and find that author responses to such reviews are longer and that their reviewers reply less often. Unlike these studies, we count individual experiment requests and label their cost, record whether the authors ran each requested experiment, and then follow the reviewers' follow-ups and rating increases over three years of ICLR records.

\find{Rebuttals, review quality, and peer review data.} Studies of rebuttals examine whether they change reviewers' ratings \citep{kargaran2025insights,louis2026rebuttals}; datasets and metrics from the ACL community assess the substantiation \citep{guo2023substanreview}, utility for authors \citep{sadallah2025good}, and lazy thinking \citep{purkayastha2025lazyreview} of reviews; and long-term analyses examine changes in review quality \citep{kuznetsov2026decline} and the factors that affect acceptance \citep{heo2026drives}. These studies concern reviews in general, whereas we compare AI reviews with human-written reviews and measure the work that each kind asks of authors and the reviewers' subsequent engagement.

\section{Conclusion}
\label{sec:conclusion}

We followed new-experiment requests in ICLR reviewing from when they were made to when they were answered, and compared AI reviews and human-written reviews of the same paper. AI reviews made more new-experiment requests, and the additional requests appeared even when LLMs wrote reviews of the same papers directly, with no reviewer involved. Authors in 2026 ran more experiments for AI reviews, but the reviewers who submitted AI reviews followed up less often after the rebuttal and, in 2024 and 2025, raised their ratings less often. The differences that accompany AI reviews therefore extend beyond the review text to the authors' workload during the rebuttal period and to the reviewers' subsequent engagement. Policies on LLM use may need to cover the stages after the rebuttal as well.

\section*{Limitations}

\paragraph{Venues and Fields.} Our analysis covers one conference, ICLR, whose open review process and mostly machine learning submissions differ from those of venues such as ACL. Extending the analysis to other venues and fields is left for future work.

\paragraph{Detection and Labeling.} The AI labels of all years come from one detector, EditLens, and our main comparisons use only the reviews in its top and bottom buckets, where its labels are most certain. LLMs labeled the requests, author responses, and meta-reviews, and human annotators validated samples of these labels. Repeating the analyses with other detectors is a natural extension.

\paragraph{Observational Design.} The analyses of actual review records are observational: within-paper pairing holds the paper and the authors fixed but not the reviewer. The experiment in Section~\ref{sec:models} concerns only the number of requests, so the differences in follow-up and rating increases remain associations with AI reviews. Estimating the effect of LLM use on reviewer engagement is left for future work.

\paragraph{Reviews Written by Models.} Each condition in Section~\ref{sec:models} used one wording of the prompt, and the models read the arXiv version of each paper, which, like its reviews, was public before the models' knowledge cutoffs (Appendix~\ref{app:models-cutoff}). Other wordings and the submitted versions of the papers remain to be tested.

\paragraph{The Halted ICLR 2026 Discussion.} Because the ICLR 2026 discussion period was halted partway through, the follow-ups for that year cover only the discussion before the halt, and the analysis of rating increases uses 2024 and 2025. Repeating both analyses on the complete ICLR 2027 records is left for future work.

\section*{Ethics Statement}

\paragraph{Data Sources and Personal Information.} This study uses the review records that ICLR makes public on OpenReview and publicly released AI labels; we collected no non-public information. OpenReview releases reviews and comments under the CC BY 4.0 license, and the public EditLens model \citep{pangram2025editlensmodel} is released under CC BY-NC-SA 4.0; we used both for research only. All reviewers are anonymous on the platform, and we made no attempt to identify any reviewer or author. Results are reported only in aggregate, and the review excerpts quoted in the paper contain no personally identifiable information. Samples of the model labels were validated by three graduate student volunteers, who were not paid and consented to the use of their annotations.

\paragraph{Intended Use.} Because the detector's labels are probabilistic judgments, our analysis uses them at the aggregate level and does not support using them to make a determination about, or take action against, any individual review or its reviewer. Our findings should not be read as an argument against reviewers using LLMs to assist their writing.

\bibliography{references}

\appendix
\newcommand{\lab}[1]{\texttt{#1}}
\newenvironment{instr}{\par\begingroup\small\raggedright\setlength{\parindent}{0pt}\setlength{\parskip}{3pt}%
  \setlist[itemize]{leftmargin=1.1em, itemsep=0pt, parsep=0pt, topsep=1pt}}{\par\endgroup}

\renewcommand{\topfraction}{0.9}\renewcommand{\dbltopfraction}{0.9}
\renewcommand{\textfraction}{0.05}\renewcommand{\floatpagefraction}{0.8}\renewcommand{\dblfloatpagefraction}{0.8}
\setcounter{topnumber}{3}\setcounter{dbltopnumber}{3}\setcounter{totalnumber}{5}
\makeatletter\setlength{\@fptop}{0pt}\setlength{\@dblfptop}{0pt}\makeatother
\setlength{\dbltextfloatsep}{14pt plus 2pt minus 4pt}\setlength{\textfloatsep}{14pt plus 2pt minus 4pt}

\section{Details of the AI Labels and the Labeling}
\label{app:labels}

This appendix supplements Sections~\ref{sec:data} and~\ref{sec:method} with checks of the AI labels, the instructions for the three labeling tasks, and the details of the human validation of the labels.

\subsection{Checks of the AI Labels}
\label{app:detector}

This subsection reports two checks of the AI labels described in Section~\ref{sec:pairing}: a test of the public EditLens model on reviews of known origin, and a comparison of the 2026 results under the labels of this model and under the labels released by Pangram.

\find{Test on reviews of known origin.} The AI labels for 2024 and 2025 come from the public EditLens model, which assigns each review to one of four buckets, whereas the labels released for 2026 have five. To check whether the top and bottom buckets of this model separate LLM-generated from human-written reviews, we tested it on two sets of reviews of known origin. The human-written set consists of the 2,592 ICLR 2017 reviews in PeerRead \citep{kang2018peerread}, written in late 2016, before ChatGPT \citep{openai2022chatgpt} was released. For the LLM-generated set, we drew 60 papers at random from the ICLR 2026 submissions and gave the title and abstract of each to Claude Sonnet 5.5, Gemini 4 Hydrogen, Gemini 3.8 Flash and GPT-OSS 120B \citep{openai2025gptoss}. Each model was asked to write a review that follows the ICLR review form, which yielded 239 reviews in total.

\begin{table}[ht]
\centering\small\setlength{\tabcolsep}{4pt}
\begin{tabular}{@{}lrrrr@{}}
\toprule
 & $n$ & AI & Middle & Human \\
\midrule
Human-written, ICLR 2017 & 2,592 & 0 & 12 & 2,580 \\
LLM-generated, total & 239 & 178 & 61 & 0 \\
\quad Gemini 4 Hydrogen & 60 & 56 & 4 & 0 \\
\quad Gemini 3.8 Flash & 60 & 50 & 10 & 0 \\
\quad GPT-OSS 120B & 59 & 58 & 1 & 0 \\
\quad Claude Sonnet 5.5 & 60 & 14 & 46 & 0 \\
\bottomrule
\end{tabular}
\caption{Classification of reviews of known origin by the public EditLens model. $n$ is the number of reviews; ``AI'' counts reviews in the top bucket, classified as AI-generated; ``Human'' counts reviews in the bottom bucket, classified as human-written; and ``Middle'' counts reviews in the two middle buckets.}
\label{tab:known}
\end{table}

Table~\ref{tab:known} reports how the public model classified the two sets. No ICLR 2017 review was classified as AI-generated, and 99.5\% fell in the bottom bucket. No LLM-generated review fell in the bottom bucket; 74.5\% fell in the top bucket and the rest in the two middle buckets. Because the main comparisons for 2024 and 2025 took AI reviews only from the top bucket and human-written reviews only from the bottom bucket, no ICLR 2017 review would have entered them as an AI review, and no LLM-generated review would have entered them as a human-written review.

\find{2026 results under the public model's labels.} The 2026 results use the labels released by Pangram, whereas the 2024 and 2025 results use the public model. To check whether the 2026 results depend on this difference, we scored all 2026 reviews with the public model and took the top and bottom buckets in the same way as for 2024 and 2025. In 938 of the 3,000 review pairs, the public model placed the AI review in the top bucket and the human-written review in the bottom bucket. In these pairs, the AI review made 1.07 more new-experiment requests than the human-written review (95\% CI [0.92, 1.22]); over all 3,000 pairs, the difference was 1.12. When we re-paired the reviews using only the public model's labels, the within-paper difference in follow-up was $-$7.2 percentage points (95\% CI [$-$9.0, $-$5.5]) among the 3,759 papers with an author response; under the released labels, it was $-$6.3 percentage points. The 2026 results therefore changed little when the labels came from the same model as those for 2024 and 2025.

\subsection{Instructions for Labeling Requests, Responses and Meta-Reviews}
\label{app:instructions}

The labeling models described in Section~\ref{sec:method} received the instructions in Figures~\ref{fig:instr-req}--\ref{fig:instr-meta} for three tasks: extracting the experiment requests in a review, labeling how the authors responded to each new-experiment request, and judging whether and how the meta-review mentioned each request. The figures give the decision rules verbatim and omit the input and output formats.

\begin{figure*}[t]
\begin{lstlisting}[breakatwhitespace,title={Instructions for extracting experiment requests}]
For each review, list every distinct request for additional empirical work or analysis the reviewer asks the authors to do.

Count as a request:
- Direct asks: "The authors should compare with X", "Please add an ablation of Y".
- Complaints that imply a missing experiment: "No ablation is provided for the gating module", "Evaluation is limited to two datasets".
- Questions that ask for results: "Can the authors report results on ImageNet?", "How does the method perform with larger models?"

Do not count:
- Summary or praise: "The paper conducts extensive ablations", "Results outperform strong baselines".
- Clarification of writing, notation, typos, missing citations, or explaining a design choice in words only.
- Novelty complaints that ask for no new work ("limited novelty compared to X").
- If the same request appears twice (e.g., in weaknesses and again in questions), count it once.

Fields for each request:
- quote: up to 25 words copied verbatim from the review.
- category: one of
  - dataset_task: new datasets, benchmarks, tasks, domains, environments, modalities, languages
  - baseline: additional baselines or comparisons with other methods
  - ablation: ablating components, hyperparameter or sensitivity analysis
  - scale: larger or different models, backbones, architectures, scales
  - efficiency: runtime, memory, FLOPs, cost measurements
  - statistics: more seeds, variance, confidence intervals, significance tests
  - human_eval: human studies or human annotation
  - analysis_existing: analysis of existing results or outputs without new runs (error analysis, qualitative examples, visualization)
  - theory: proofs, theoretical analysis, formal guarantees
  - other_experiment: any other new experiment
- cost: what it would take the authors
  - high: collect new data or run a human study; train or fine-tune models from scratch or at larger scale; or many new runs (e.g., rerun all methods on a new benchmark suite)
  - medium: new runs within the existing setup (one or two more baselines, ablating components, one more standard dataset, more seeds)
  - low: no new training runs (report numbers that likely exist, timing measurements, analysis or visualization of existing outputs)
- specific: true if it names a concrete dataset, baseline, model, or setting; false if generic ("more datasets", "stronger baselines").
\end{lstlisting}
\caption{Instructions for extracting the experiment requests in a review.}
\label{fig:instr-req}
\end{figure*}

\subsection{Human Validation of the Labels}
\label{app:human}

This subsection details the human validation summarized in Section~\ref{sec:validation}. The three graduate student volunteers carried out the two rounds described there, and one author carried out a third. In all three rounds, the annotators worked on offline web pages, and each page showed the review, the author response or the meta-review, together with the definitions of the labels, but not the review's AI label. Each round drew half of its items from AI reviews and half from human-written reviews, and we drew at most one request from each review, each response thread and each meta-review, except in the task that checked the extracted requests review by review.

\begin{table}[t]
\centering\small\setlength{\tabcolsep}{4pt}
\begin{tabular}{@{}lrrr@{}}
\toprule
 & Items & Annotators & Model \\
\midrule
\multicolumn{4}{@{}l}{\textit{First validation round}} \\
\quad Extracted request is valid & 30 & -- & 87 / 87 \\
\quad Authors ran the experiment & 100 & 1.00 & 0.90 \\
\quad Declined with an argument & 100 & 0.81 & 0.77 \\
\quad Uptake in the meta-review & 60 & 0.75 & 0.87 \\
\quad Mention in the meta-review & 60 & 0.81 & 0.86 \\
\multicolumn{4}{@{}l}{\textit{Second validation round}} \\
\quad Request category & 90 & 0.93 & 0.83 \\
\quad Cost, three levels & 90 & 0.86 & 0.90 \\
\quad Authors ran the experiment & 60 & 0.97 & 0.92 \\
\quad Declined with an argument & 60 & 0.89 & 0.70 \\
\multicolumn{4}{@{}l}{\textit{Third validation round}} \\
\quad Cost, three levels & 60 & -- & 0.89 \\
\bottomrule
\end{tabular}
\caption{Agreement in the three validation rounds. ``Annotators'' is Fleiss' $\kappa$ among the three annotators. ``Model'' is Cohen's $\kappa$ between the labels used in the analysis (the Gemini 4 Hydrogen labels for cost) and the annotators' majority vote, or the single annotator in the third round; for ``Extracted request is valid'' it is the number of extracted requests that the annotators judged valid, and the item count is the number of reviews. ``Uptake in the meta-review'' uses the four uptake labels in Figure~\ref{fig:instr-meta}.}
\label{tab:human}
\end{table}

\find{First validation round (three annotators, 190 items).} The first round checked whether the model extracted the requests correctly and whether its labels of the author responses and of the meta-reviews agreed with those of the annotators. For the extraction, the annotators read 30 reviews together with the 87 requests that the model had extracted from them, judged whether each request was valid, and recorded any requests that the model had missed. All three annotators judged all 87 requests valid, and they found 2, 1 and 1 missed requests, respectively. For the other two checks, the annotators labeled, without seeing the model's answers, how the authors responded to each of 100 new-experiment requests and how the meta-review took up each of 60 new-experiment requests, using the four uptake labels in Figure~\ref{fig:instr-meta}.

\find{Second validation round (three annotators, 150 items).} The second round checked the category and cost labels, which the first round had not covered, and checked the response labels a second time. The annotators labeled the category and the cost of 90 new-experiment requests, stratified by review source and cost level with 15 requests per stratum, and how the authors responded to 60 new-experiment requests, stratified by review source and response label. The pages showed none of the model's answers.

\find{Third validation round (one author, 60 items).} To check the cost labels for 2025, one author annotated the cost of 60 new-experiment requests from that year, stratified by review source and cost level, without seeing the model's answers.

Table~\ref{tab:human} reports the agreement for each judgment. Across the judgments, Cohen's $\kappa$ between the labels used in the analysis and the human labels ranged from 0.70 to 0.92, and Fleiss' $\kappa$ among the three annotators ranged from 0.75 to 1.00. For the three cost levels in the second round, $\kappa$ between the model labels and the annotators' majority vote was 0.90 for Gemini 4 Hydrogen and 0.75 for Claude Sonnet 5.5; we therefore used the Gemini 4 Hydrogen labels for cost.

\begin{figure*}[t]
\begin{lstlisting}[breakatwhitespace,title={Instructions for labeling author responses}]
For each numbered request, decide how the authors responded to it. Status (pick one per request):
- ran_new: the authors report new results that cover the request as asked (new numbers, a new table or figure described with results, "we ran X and found Y").
- partial: new results for only part of what was asked: one of several datasets, baselines or models, a smaller scale than asked, or a preliminary number with the rest promised.
- will_add: the authors agree and promise to add it later (camera-ready, final version) but report no new results now.
- declined_resources: the authors do not run it and give a resource limit as the reason: compute, GPUs, time, budget, human annotators, or data access or licensing.
- declined_argued: the authors do not run it and give reasons why it is not needed or not appropriate. This covers: out of scope or a different setting; the method is general or agnostic, so the variant would not change anything; the chosen setting or design is justified; the comparison is unfair or not applicable; a suitable benchmark or baseline does not exist; the existing evidence is enough in their view; or a claim about what the result would be, stated without new numbers.
- pointed_existing: the authors name specific results already in the paper or appendix (a table, figure or section) that contain the evidence the reviewer asked for.
- clarified: the request turns out not to need a new run once a misunderstanding is fixed: the reviewer misread the setup, asked about a detail the paper already states, or asked a question that a factual answer settles (for example "which learning rate did you use?").
- not_addressed: the replies do not respond to this request, or there are no replies.

Boundaries:
- Polite framing does not change the label. If the reviewer asked for an experiment and the authors explain why they will not run it, use declined_argued, even when the reply opens with "to clarify".
- Use clarified only when, after the explanation, nothing the reviewer asked for is still missing. If the explanation amounts to "we do not need to run that because ...", use declined_argued.
- Use pointed_existing only when the cited place really contains the requested evidence. If the authors cite a section that does not contain the requested comparison or result and say it is enough, use declined_argued.
- A missing or unsuitable benchmark, or an incompatible setting, is a reason, not a resource limit: use declined_argued. If a reply gives both a resource limit and other reasons, use declined_resources.
- If the authors ran it after first arguing, use ran_new or partial.
\end{lstlisting}
\caption{Instructions for labeling how the authors responded to each new-experiment request.}
\label{fig:instr-resp}
\end{figure*}

\begin{figure*}[t]
\begin{lstlisting}[breakatwhitespace,title={Instructions for labeling meta-reviews}]
For each numbered request, decide whether the meta-review mentions that specific request, and if so, how.

A request is mentioned only if the meta-review refers to the same missing experiment or analysis in a way a reader could tie to this request. That means the meta-review does at least one of these:
- names the thing the request asks for: the dataset, benchmark, baseline or method, model or scale, component to ablate, metric, statistic, or kind of evaluation (for example "no comparison to TVM", "only tested on 7B models", "no variance across seeds", "lacks human evaluation");
- describes the specific gap the request targets, even in other words (for example "evaluation limited to two benchmarks" for a request to add datasets; "unclear whether gains come from the new loss" for a request to ablate that loss).

These do NOT count as mentioning any particular request; label the request not_mentioned if nothing more specific is said about it:
- statements about concerns or experiments in general: "the rebuttal addressed most concerns", "other questions about implementation and experiments were appropriately addressed", "reviewers appreciated the additional experiments", "the negative reviews do not raise fundamental issues", "concerns about the experiments remain";
- a broad area with no indication of which gap: "the empirical evaluation is weak", "limited experimental validation", "the experimental setting is not general";
- a reviewer named without the content: "Reviewer tdxY's concerns were resolved".

If the meta-review attributes a specific concern to a reviewer id, it counts for that reviewer's matching request. If it names a different reviewer, or no reviewer, the same specific concern still counts for any listed request with that content.

Uptake (pick one per request):
- weakness_remaining: the request is mentioned (by the rule above) and the meta-review treats its gap as still open or as a point against the paper. This includes cases where the authors ran the experiment but the meta-review says the new results do not resolve the concern.
- addressed: the request is mentioned and the meta-review says the authors resolved or answered it (ran it, explained it away, or the reviewer was satisfied).
- neutral_mention: the request is mentioned but the meta-review does not say whether it is resolved.
- not_mentioned: the request is not mentioned by the rule above.

If one part of the meta-review calls a gap resolved and another part still counts it against the paper, use weakness_remaining.
\end{lstlisting}
\caption{Instructions for judging whether and how the meta-review mentioned each request.}
\label{fig:instr-meta}
\end{figure*}

\section{Additional Results}
\label{app:results}

This appendix supplements Section~\ref{sec:results} with the results under the labels of a second model, the requests by category and cost level, the robustness of the difference in requests, the requests mentioned in meta-reviews, the differences in follow-up and rating increases by subset and year, and example review pairs.

\subsection{Results under the Labels of a Second Model}
\label{app:relabel}

To check whether the results of Sections~\ref{sec:requests}--\ref{sec:followup} depend on the model that produced the labels, we relabeled the experiment requests, the author responses and the meta-reviews independently with Gemini 4 Hydrogen, following the instructions in Appendix~\ref{app:instructions}. The two sets of labels agreed closely: over the 9,800 relabeled reviews, the correlation between them in the number of new-experiment requests per review was 0.89--0.93 across the sets of pairs that were labeled separately, and $\kappa$ for whether the authors ran the experiment was 0.91.

\begin{table*}[t]
\centering\small
\begin{tabular}{@{}lrr@{}}
\toprule
 & Main-text labels & Gemini 4 Hydrogen \\
\midrule
\multicolumn{3}{@{}l}{\textit{New-experiment requests}} \\
\quad 2026, 3,000 pairs & +1.12\,{\scriptsize$\pm$0.08} & +1.09\,{\scriptsize$\pm$0.08} \\
\quad 2025, 1,000 pairs & +0.45\,{\scriptsize$\pm$0.13} & +0.38\,{\scriptsize$\pm$0.13} \\
\quad Lightly AI-edited, 300 pairs & $-$0.04\,{\scriptsize$\pm$0.23} & +0.05\,{\scriptsize$\pm$0.22} \\
\quad Moderately AI-edited, 300 pairs & $-$0.01\,{\scriptsize$\pm$0.24} & +0.01\,{\scriptsize$\pm$0.23} \\
\quad Heavily AI-edited, 300 pairs & +0.42\,{\scriptsize$\pm$0.24} & +0.53\,{\scriptsize$\pm$0.22} \\
\quad Fully AI-generated, 300 of the 3,000 pairs & +1.28\,{\scriptsize$\pm$0.29} & +1.20\,{\scriptsize$\pm$0.25} \\
\multicolumn{3}{@{}l}{\textit{Experiments the authors ran}} \\
\quad 2026, 1,896 papers & +0.42\,{\scriptsize$\pm$0.07} & +0.39\,{\scriptsize$\pm$0.07} \\
\quad 2025, 583 papers & $-$0.01\,{\scriptsize$\pm$0.11} & $-$0.02\,{\scriptsize$\pm$0.11} \\
\multicolumn{3}{@{}l}{\textit{After the authors ran experiments (percentage points)}} \\
\quad 2026, follow-up & $-$7.2\,{\scriptsize$\pm$2.8} & $-$7.5\,{\scriptsize$\pm$3.0} \\
\quad 2025, rating increase & $-$11.3\,{\scriptsize$\pm$5.6} & $-$11.5\,{\scriptsize$\pm$5.8} \\
\multicolumn{3}{@{}l}{\textit{Share mentioned in meta-reviews (percentage points)}} \\
\quad 2026, 1,826 papers & $-$3.5\,{\scriptsize$\pm$1.9} & $-$1.9\,{\scriptsize$\pm$1.9} \\
\quad 2025, 604 papers & 0.0\,{\scriptsize$\pm$3.5} & +1.4\,{\scriptsize$\pm$3.3} \\
\bottomrule
\end{tabular}
\caption{Differences, AI review minus human-written review, under the labels used in the main text and under the relabeling by Gemini 4 Hydrogen. Rows under ``After the authors ran experiments'' compare the proportion among AI reviews with the proportion among human-written reviews, as in Table~\ref{tab:follow}; all other rows are within-paper differences. $\pm$ denotes the half-width of the 95\% bootstrap confidence interval over papers.}
\label{tab:models}
\end{table*}

Table~\ref{tab:models} compares the differences between AI reviews and human-written reviews under the two sets of labels. In line with this agreement, the relabeling changed every difference reported in Sections~\ref{sec:requests}--\ref{sec:followup} by at most 0.11 requests per review or 0.7 percentage points, and each interval either excluded zero under both sets of labels or included it under both.

\subsection{Requests by Category and Cost Level}
\label{app:cat}

Section~\ref{sec:requests} reports which categories account for the additional new-experiment requests in 2026 (Figure~\ref{fig:requests}a) and how many high-cost requests the two kinds of review made in 2026 and 2025. This subsection gives the mean numbers of requests per review behind these results for both years, first by category and then by cost level.

\begin{table*}[t]
\centering\small
\begin{tabular}{@{}lrrrrrr@{}}
\toprule
 & \multicolumn{3}{c}{2026, 3,000 pairs} & \multicolumn{3}{c}{2025, 1,000 pairs} \\
\cmidrule(lr){2-4}\cmidrule(l){5-7}
Category & AI & Human & Diff. & AI & Human & Diff. \\
\midrule
Dataset or task & 0.54 & 0.35 & +0.19\,{\scriptsize$\pm$0.03} & 0.53 & 0.31 & +0.23\,{\scriptsize$\pm$0.05} \\
Baseline & 0.48 & 0.52 & $-$0.03\,{\scriptsize$\pm$0.03} & 0.39 & 0.52 & $-$0.13\,{\scriptsize$\pm$0.05} \\
Ablation & 0.83 & 0.46 & +0.38\,{\scriptsize$\pm$0.04} & 0.49 & 0.39 & +0.10\,{\scriptsize$\pm$0.06} \\
Scale & 0.19 & 0.16 & +0.04\,{\scriptsize$\pm$0.02} & 0.19 & 0.14 & +0.05\,{\scriptsize$\pm$0.03} \\
Efficiency & 0.39 & 0.20 & +0.19\,{\scriptsize$\pm$0.02} & 0.32 & 0.18 & +0.14\,{\scriptsize$\pm$0.04} \\
Statistics & 0.14 & 0.07 & +0.07\,{\scriptsize$\pm$0.02} & 0.03 & 0.07 & $-$0.03\,{\scriptsize$\pm$0.02} \\
Human evaluation & 0.09 & 0.05 & +0.04\,{\scriptsize$\pm$0.01} & 0.04 & 0.03 & +0.01\,{\scriptsize$\pm$0.01} \\
Other new experiment & 0.67 & 0.42 & +0.25\,{\scriptsize$\pm$0.04} & 0.51 & 0.44 & +0.07\,{\scriptsize$\pm$0.06} \\
\midrule
New-experiment requests, total & 3.35 & 2.23 & +1.12\,{\scriptsize$\pm$0.08} & 2.51 & 2.06 & +0.45\,{\scriptsize$\pm$0.13} \\
\midrule
Analysis of existing results & 0.54 & 0.38 & +0.16\,{\scriptsize$\pm$0.03} & 0.32 & 0.37 & $-$0.05\,{\scriptsize$\pm$0.05} \\
Theory & 0.16 & 0.09 & +0.07\,{\scriptsize$\pm$0.02} & 0.10 & 0.07 & +0.04\,{\scriptsize$\pm$0.03} \\
\bottomrule
\end{tabular}
\caption{Mean number of requests per review in each category, and the within-paper difference, AI review minus human-written review. $\pm$ denotes the half-width of the 95\% bootstrap confidence interval over papers.}
\label{tab:cat}
\end{table*}

Table~\ref{tab:cat} reports the mean number of requests per review in each category and the within-paper difference for 2026 and 2025; its last two rows, analysis of existing results and theory, are not counted as new-experiment requests because they require no new experiments. In both years, AI reviews made more requests than human-written reviews for datasets or tasks, ablations and efficiency, and about as many or fewer requests for baselines ($-$0.03 in 2026 and $-$0.13 in 2025). The total difference was larger in 2026 than in 2025 (+1.12 versus +0.45), and so were the differences in ablations (+0.38 versus +0.10) and in other new experiments (+0.25 versus +0.07).

\begin{table*}[t]
\centering\small
\begin{tabular}{@{}lrrrrrr@{}}
\toprule
 & \multicolumn{3}{c}{2026, 3,000 pairs} & \multicolumn{3}{c}{2025, 1,000 pairs} \\
\cmidrule(lr){2-4}\cmidrule(l){5-7}
Cost level & AI & Human & Diff. & AI & Human & Diff. \\
\midrule
High & 0.57 & 0.33 & +0.23\,{\scriptsize$\pm$0.03} & 0.47 & 0.27 & +0.20\,{\scriptsize$\pm$0.05} \\
Medium & 1.99 & 1.34 & +0.66\,{\scriptsize$\pm$0.07} & 1.43 & 1.30 & +0.13\,{\scriptsize$\pm$0.10} \\
Low & 0.48 & 0.28 & +0.20\,{\scriptsize$\pm$0.03} & 0.30 & 0.25 & +0.05\,{\scriptsize$\pm$0.04} \\
\midrule
Total & 3.04 & 1.95 & +1.09\,{\scriptsize$\pm$0.08} & 2.20 & 1.82 & +0.38\,{\scriptsize$\pm$0.13} \\
\bottomrule
\end{tabular}
\caption{Mean number of new-experiment requests per review at each cost level, and the within-paper difference. The requests and their cost levels are those extracted and labeled by Gemini 4 Hydrogen (Appendix~\ref{app:relabel}), so the totals differ from those in Table~\ref{tab:cat}. $\pm$ denotes the half-width of the 95\% bootstrap confidence interval over papers.}
\label{tab:cost}
\end{table*}

Table~\ref{tab:cost} splits the new-experiment requests by cost level. Because it uses the requests and cost levels from the Gemini 4 Hydrogen labeling (Appendix~\ref{app:relabel}), its totals differ from those in Table~\ref{tab:cat}. In 2026, medium-cost requests accounted for most of the difference (+0.66 of +1.09), whereas high-cost and low-cost requests contributed +0.23 and +0.20. In 2025, high-cost requests accounted for about half of the smaller difference (+0.20 of +0.38).

\subsection{Robustness of the Difference in Requests}
\label{app:robust}

To check whether the difference in new-experiment requests reported in Section~\ref{sec:requests} is confined to particular papers or reviews, we split the 3,000 review pairs from 2026 by the final decision on the paper, by tercile of the paper's mean rating, and by which of the two reviews gave the higher rating, stated the higher confidence or was longer (Table~\ref{tab:sub}). Table~\ref{tab:area} splits the same pairs by the primary research area of the submission.

\begin{table}[t]
\centering\small\setlength{\tabcolsep}{4pt}
\begin{tabular}{@{}lrr@{}}
\toprule
Group & Pairs & Diff. \\
\midrule
\multicolumn{3}{@{}l}{\textit{Final decision}} \\
\quad Accepted & 809 & +1.26\,{\scriptsize$\pm$0.17} \\
\quad Rejected & 1,306 & +1.09\,{\scriptsize$\pm$0.13} \\
\quad Withdrawn & 759 & +1.03\,{\scriptsize$\pm$0.17} \\
\quad Desk rejected & 126 & +1.19\,{\scriptsize$\pm$0.37} \\
\multicolumn{3}{@{}l}{\textit{Paper mean rating}} \\
\quad Low & 1,000 & +1.12\,{\scriptsize$\pm$0.15} \\
\quad Medium & 1,062 & +1.00\,{\scriptsize$\pm$0.14} \\
\quad High & 938 & +1.27\,{\scriptsize$\pm$0.15} \\
\multicolumn{3}{@{}l}{\textit{Ratings of the two reviews}} \\
\quad AI review higher & 1,197 & +0.97\,{\scriptsize$\pm$0.13} \\
\quad Equal & 985 & +1.09\,{\scriptsize$\pm$0.16} \\
\quad AI review lower & 818 & +1.38\,{\scriptsize$\pm$0.16} \\
\multicolumn{3}{@{}l}{\textit{Reviewer confidence}} \\
\quad AI review higher & 857 & +1.43\,{\scriptsize$\pm$0.16} \\
\quad Equal & 1,156 & +1.07\,{\scriptsize$\pm$0.13} \\
\quad AI review lower & 987 & +0.92\,{\scriptsize$\pm$0.14} \\
\multicolumn{3}{@{}l}{\textit{Review length}} \\
\quad AI review longer & 1,848 & +1.56\,{\scriptsize$\pm$0.10} \\
\quad AI review shorter or equal & 1,152 & +0.42\,{\scriptsize$\pm$0.13} \\
\bottomrule
\end{tabular}
\caption{Within-paper difference in new-experiment requests in 2026, grouped by characteristics of the paper and of the reviews. $\pm$ denotes the half-width of the 95\% bootstrap confidence interval over papers.}
\label{tab:sub}
\end{table}

\begin{table}[t]
\centering\footnotesize
\begin{tabular}{@{}>{\raggedright\arraybackslash}p{0.60\columnwidth}rr@{}}
\toprule
Research area & Pairs & Diff. \\
\midrule
Foundation or frontier models, including LLMs & 425 & +1.13\,{\scriptsize$\pm$0.24} \\
Applications to vision, audio, language, other modalities & 406 & +0.87\,{\scriptsize$\pm$0.22} \\
Alignment, fairness, safety, privacy, societal considerations & 245 & +1.02\,{\scriptsize$\pm$0.28} \\
Datasets and benchmarks & 225 & +1.24\,{\scriptsize$\pm$0.30} \\
Generative models & 223 & +0.94\,{\scriptsize$\pm$0.32} \\
Reinforcement learning & 176 & +0.99\,{\scriptsize$\pm$0.32} \\
Representation learning & 157 & +1.29\,{\scriptsize$\pm$0.37} \\
Applications to physical sciences & 149 & +1.37\,{\scriptsize$\pm$0.44} \\
Other topics in machine learning & 125 & +1.17\,{\scriptsize$\pm$0.36} \\
Optimization & 120 & +1.52\,{\scriptsize$\pm$0.41} \\
Interpretability and explainable AI & 114 & +1.00\,{\scriptsize$\pm$0.41} \\
Learning on graphs and other geometries \& topologies & 87 & +1.31\,{\scriptsize$\pm$0.45} \\
Transfer learning, meta learning, and lifelong learning & 85 & +1.13\,{\scriptsize$\pm$0.57} \\
Learning on time series and dynamical systems & 84 & +0.71\,{\scriptsize$\pm$0.49} \\
Applications to robotics, autonomy, planning & 81 & +1.53\,{\scriptsize$\pm$0.46} \\
Learning theory & 77 & +0.97\,{\scriptsize$\pm$0.40} \\
Applications to neuroscience \& cognitive science & 64 & +1.09\,{\scriptsize$\pm$0.59} \\
Probabilistic methods & 59 & +1.39\,{\scriptsize$\pm$0.56} \\
Neurosymbolic \& hybrid AI systems & 36 & +2.19\,{\scriptsize$\pm$0.82} \\
Causal reasoning & 32 & +1.44\,{\scriptsize$\pm$0.58} \\
Infrastructure, software libraries, hardware, systems & 30 & +1.03\,{\scriptsize$\pm$0.95} \\
\bottomrule
\end{tabular}
\caption{Within-paper difference in new-experiment requests in 2026, grouped by the primary research area of the ICLR submission. $\pm$ denotes the half-width of the 95\% bootstrap confidence interval over papers.}
\label{tab:area}
\end{table}

The difference was positive in every group of Table~\ref{tab:sub} and in every research area of Table~\ref{tab:area}, and no interval contained zero; across the 21 research areas, it ranged from +0.71 for learning on time series and dynamical systems to +2.19 for neurosymbolic and hybrid AI systems. Among the characteristics in Table~\ref{tab:sub}, the difference varied most with review length: AI reviews made 1.56 more requests when they were longer than the human-written review of the same paper, whereas they made 0.42 more when they were shorter or equally long. Smaller contrasts appeared for rating and confidence: the difference was larger when the AI review gave the lower rating (+1.38, compared with +0.97 when it gave the higher rating) and when it stated the higher confidence (+1.43, compared with +0.92 when it stated the lower confidence).

Because the difference varied with the length, rating and confidence of the two reviews, and AI reviews were longer on average (505 words, compared with 434 words for human-written reviews), we fitted a linear regression of each pair's difference in the number of new-experiment requests on its differences in word count, confidence and rating. The intercept, which corresponds to two reviews that are equal in all three, was 0.97 requests (95\% CI [0.89, 1.06]). Each additional 1,000 words of length difference between the AI review and the human-written review was associated with 2.25 more requests (95\% CI [1.86, 2.66]).

\begin{table*}[t]
\centering\small
\begin{tabular}{@{}lrrr@{}}
\toprule
 & Papers & Follow-up & Rating increase \\
\midrule
\multicolumn{4}{@{}l}{\textit{2026}} \\
\quad Reviews with author response & 6,685 & $-$6.3\,{\scriptsize$\pm$1.2} & -- \\
\quad Papers with equal ratings & 3,302 & $-$5.8\,{\scriptsize$\pm$1.9} & -- \\
\quad Reviews with experiments run & 1,948 & $-$7.2\,{\scriptsize$\pm$2.8} & -- \\
\quad Both reviews with experiments run & 1,333 & $-$6.9\,{\scriptsize$\pm$3.1} & -- \\
\quad Reviews only declined & 612 & $-$6.5\,{\scriptsize$\pm$5.6} & -- \\
\multicolumn{4}{@{}l}{\textit{2025}} \\
\quad Reviews with author response & 2,218 & $-$12.8\,{\scriptsize$\pm$2.3} & $-$8.5\,{\scriptsize$\pm$2.2} \\
\quad Reviews with experiments run & 602 & $-$12.4\,{\scriptsize$\pm$5.4} & $-$11.3\,{\scriptsize$\pm$5.6} \\
\quad Both reviews with experiments run & 352 & $-$12.2\,{\scriptsize$\pm$6.5} & $-$12.5\,{\scriptsize$\pm$6.7} \\
\quad Reviews only declined & 263 & $-$22.2\,{\scriptsize$\pm$10.5} & $-$3.3\,{\scriptsize$\pm$8.6} \\
\quad Reviews with author response, relaxed threshold & 3,431 & $-$11.5\,{\scriptsize$\pm$1.7} & $-$7.0\,{\scriptsize$\pm$1.7} \\
\multicolumn{4}{@{}l}{\textit{2024}} \\
\quad Reviews with author response & 606 & $-$13.5\,{\scriptsize$\pm$4.0} & $-$6.5\,{\scriptsize$\pm$3.4} \\
\quad Reviews with author response, relaxed threshold & 1,041 & $-$9.0\,{\scriptsize$\pm$3.2} & $-$5.7\,{\scriptsize$\pm$2.7} \\
\bottomrule
\end{tabular}
\caption{Differences in reviewer follow-up and rating increases, AI review minus human-written review, in percentage points. The rows ``Reviews with experiments run'' and ``Reviews only declined'' compare the proportion among AI reviews with the proportion among human-written reviews; all other rows are within-paper differences. $\pm$ denotes the half-width of the 95\% bootstrap confidence interval over papers.}
\label{tab:follow}
\end{table*}

\begin{table*}[t]
\centering\small
\begin{tabularx}{\textwidth}{@{}lYll@{}}
\toprule
Review & New-experiment request (quoted from the review) & Category & Author response \\
\midrule
\multicolumn{4}{@{}l}{\textit{Paper 1, both reviews gave a rating of 4}} \\
Human & ``what is the effect of each retrieval since they are designed separately for each memory type'' & Ablation & Ran \\
 & \multicolumn{3}{l}{\textit{The reviewer followed up after the author response}} \\
\addlinespace
AI & ``Can the authors provide evidence or analysis showing that the observed performance improvement specifically arises from type-adaptive retrieval'' & Ablation & Ran \\
 & ``Why were personalized or task-oriented benchmarks (e.g., PerLTQA, MEMTRACK) not included in evaluation'' & Dataset or task & Ran in part \\
 & ``Have the authors tested it on out-of-domain data or with alternative encoders (e.g., DeBERTa, RoBERTa) to assess robustness?'' & Other new experiment & Ran \\
 & \multicolumn{3}{l}{\textit{The reviewer did not follow up}} \\
\midrule
\multicolumn{4}{@{}l}{\textit{Paper 2, both reviews gave a rating of 4}} \\
Human & ``limits the robustness and generalizability of the technique in relation to the underlying methods when compared with another well-tuned learning rate (iterative or fixed)'' & Baseline & Ran in part \\
 & \multicolumn{3}{l}{\textit{The reviewer followed up after the author response}} \\
\addlinespace
AI & ``Why is this linear t-weighting superior to a simple, unweighted average or a more standard exponential moving average?'' & Ablation & Ran \\
 & ``What happens if this annealing is removed and $\gamma_{k,t} = \gamma_k$ is held constant? What if the annealing is exponential instead of linear?'' & Ablation & Ran \\
 & ``How sensitive is the method to this choice? What if $\omega=0.5$ (median) or $\omega=0.01$ were used?'' & Ablation & Ran in part \\
 & ``it introduces at least four new, sensitive hyperparameters: $\eta_2$ (secondary learning rate), $\lambda_{min}$, $\lambda_{max}$ (clamping bounds), and $\omega$'' & Ablation & Ran in part \\
 & \multicolumn{3}{l}{\textit{The reviewer did not follow up}} \\
\bottomrule
\end{tabularx}
\caption{New-experiment requests made by the human-written review and the AI review of two submissions, how the authors responded, and whether the reviewer followed up.}
\label{tab:examples}
\end{table*}

\subsection{Requests Mentioned in Meta-Reviews}
\label{app:meta}

To compare how often the AC's meta-review mentioned the requests from each of the two reviews of the same paper, we used the judgments of Claude Sonnet 5.5 described in Section~\ref{sec:followed}: for each new-experiment request, the model judged whether the meta-review mentioned the specific gap that the request targets. In the 1,826 papers from 2026 that had a meta-review and in which both paired reviews made new-experiment requests, the meta-review mentioned 0.37 more new-experiment requests from the AI review than from the human-written review (95\% CI [0.30, 0.43]), which is consistent with AI reviews making more requests. The share of requests that the meta-review mentioned, however, was 3.5 percentage points lower for the AI review in the within-paper comparison, and the shares pooled over all new-experiment requests in the 2,161 papers with a meta-review pointed in the same direction: the meta-review mentioned 47.4\% of the requests from AI reviews and 51.8\% of those from human-written reviews. In 2025, the same within-paper comparison on 604 papers gave a difference of 0.0 percentage points. Table~\ref{tab:models} lists both within-paper differences in share with their intervals, under the labels used in the main text and under the relabeling by Gemini 4 Hydrogen.

\subsection{Follow-Up and Rating Increases by Subset and Year}
\label{app:follow}

Section~\ref{sec:followup} compares follow-up and rating increases for all reviews with an author response and for reviews for which the authors ran experiments. Table~\ref{tab:follow} lists these comparisons for the three years, together with further subsets and a relaxed detection threshold. ``Reviews with experiments run'' are reviews for which the authors reported new results for at least one new-experiment request, and ``Reviews only declined'' are reviews for which the authors declined at least one request and ran none. ``Papers with equal ratings'' compares AI and human-written reviews that gave the same rating to a paper, and ``Both reviews with experiments run'' are papers in which the authors ran at least one requested experiment for each of the two reviews. The main results for 2024 and 2025 use the top and bottom buckets of the public model. To check whether these results depend on this strict criterion, we repeated the comparison for reviews with an author response using a different set of score thresholds, under which the public model yields the same shares of AI reviews and human-written reviews in 2026 as the released labels; the rows marked ``relaxed threshold'' report the results.

Reviewers who submitted AI reviews followed up less often in every subset and year of Table~\ref{tab:follow}: all differences in follow-up were negative, and none of their intervals contained zero. In 2026, the difference stayed between $-$5.8 and $-$7.2 percentage points across the subsets, whereas in 2025 it was largest for reviews whose requests were only declined ($-$22.2 percentage points). Rating increases were less frequent for AI reviews in every row that has ratings, and the only interval that contained zero was that of the 2025 reviews whose requests were only declined ($-$3.3 percentage points). Under the relaxed threshold, the differences for 2025 and 2024 were closer to zero than under the top and bottom buckets but remained negative, with intervals that excluded zero. In 2026, the follow-up rate decreased with the degree of AI involvement, consistent with these differences: among reviews with an author response, it was 31.2\% for fully human-written, 29.9\% for lightly AI-edited, 26.5\% for moderately AI-edited, 26.3\% for heavily AI-edited, and 24.7\% for fully AI-generated reviews.

\subsection{Example Review Pairs}
\label{app:examples}

Beyond the submission in Figure~\ref{fig:example}, Table~\ref{tab:examples} lists the new-experiment requests in one human-written review and one AI review of each of two further ICLR 2026 submissions; as in the equal-rating comparison of Appendix~\ref{app:follow}, the two reviews of each submission gave the same rating. In both submissions, the AI review made three or four requests, whereas the human-written review made one. The authors ran every request at least in part, yet, as in Figure~\ref{fig:example}, only the reviewers who submitted the human-written reviews followed up.

\section{Repeating the Analyses on ICLR 2027}
\label{app:y2027}

This appendix supplements Sections~\ref{sec:requests}--\ref{sec:followup} with their main analyses repeated on ICLR 2027, which changed two rules that bear on AI reviews: it required reviewers who used an LLM to also submit their own original assessment and the record of their interaction with the LLM \citep{iclr2026llmpolicy2027}, and its reviewer guidelines added an item that asks reviewers to be concise and to discuss only points that affect the acceptance decision \citep{iclr2026reviewerguidelines2027}. To see whether the differences persisted under these rules, we used the review records as of November 22, 2026. The reviews had been released to the authors on November 5, 2026, and the review process was still under way at the time of writing: by November 22 the author response period had ended, but the discussion between reviewers and ACs was still ongoing and the acceptance decisions and meta-reviews had not been released, so the meta-review analysis of Appendix~\ref{app:meta} could not be repeated.

\find{Reviews and labels for ICLR 2027.} We obtained 126,413 reviews of 40,800 submissions and their discussion records from OpenReview. Because no AI labels were publicly released for 2027, we scored the reviews with the public EditLens model in the same way as for 2024 and 2025. AI reviews made up 5.8\% (7,303 reviews) and human-written reviews 31.4\% (39,720 reviews), whereas by the same criterion AI reviews made up 12.8\% in 2026. Both kinds of review were available for 3,516 papers. As in Section~\ref{sec:pairing}, the comparisons of follow-up and rating increases require no labeling and used all of these papers in which both kinds of review received an author response, and for request-by-request labeling we sampled 1,000 of the 3,516 papers at random and took one AI review and one human-written review from each. Claude Sonnet 5.5, Gemini 4 Hydrogen and Claude Opus 5.5 each independently labeled the requests in these pairs and how the authors responded, following the instructions in Appendix~\ref{app:instructions}; across the three sets of labels, the correlation in the number of new-experiment requests per review was 0.87--0.90, and $\kappa$ for whether the authors ran the experiment was 0.88--0.93. Ratings came from the daily records of Paper Copilot \citep{yang2025papercopilot}, and we counted a rating that was higher on November 22 than on November 6 as a rating increase.

\begin{table*}[t]
\centering\small
\begin{tabular}{@{}lrrr@{}}
\toprule
 & Claude Sonnet 5.5 & Gemini 4 Hydrogen & Claude Opus 5.5 \\
\midrule
\multicolumn{4}{@{}l}{\textit{Requests made in reviews}} \\
\quad New-experiment requests & +0.31\,{\scriptsize$\pm$0.13} & +0.34\,{\scriptsize$\pm$0.13} & +0.38\,{\scriptsize$\pm$0.16} \\
\quad High-cost requests & +0.14\,{\scriptsize$\pm$0.06} & +0.08\,{\scriptsize$\pm$0.05} & +0.14\,{\scriptsize$\pm$0.05} \\
\quad Pairs & 1,000 & 1,000 & 962 \\
\multicolumn{4}{@{}l}{\textit{Experiments the authors ran}} \\
\quad Both reviews with requests and responses & +0.02\,{\scriptsize$\pm$0.16} & 0.00\,{\scriptsize$\pm$0.15} & $-$0.03\,{\scriptsize$\pm$0.16} \\
\quad Papers & 543 & 543 & 520 \\
\multicolumn{4}{@{}l}{\textit{After the authors ran experiments (percentage points)}} \\
\quad Follow-up & $-$6.0\,{\scriptsize$\pm$5.9} & $-$5.5\,{\scriptsize$\pm$5.7} & $-$5.5\,{\scriptsize$\pm$5.6} \\
\quad Rating increase & $-$9.0\,{\scriptsize$\pm$4.8} & $-$8.6\,{\scriptsize$\pm$4.8} & $-$8.0\,{\scriptsize$\pm$4.8} \\
\quad Follow-up, both reviews with experiments run & $-$5.3\,{\scriptsize$\pm$6.1} & $-$5.4\,{\scriptsize$\pm$6.0} & $-$6.0\,{\scriptsize$\pm$6.1} \\
\quad Rating increase, both reviews with experiments run & $-$7.0\,{\scriptsize$\pm$5.2} & $-$6.8\,{\scriptsize$\pm$5.1} & $-$7.0\,{\scriptsize$\pm$5.3} \\
\bottomrule
\end{tabular}
\caption{Differences for ICLR 2027, AI review minus human-written review, computed separately under the labels of each of the three models. The first two groups of rows are within-paper differences. Under ``After the authors ran experiments'', the first two rows compare the proportion among AI reviews with the proportion among human-written reviews, and the last two rows are within-paper differences. The Claude Opus 5.5 labels cover 962 pairs. For Claude Opus 5.5 in the row ``Follow-up, both reviews with experiments run'', the 95\% CI is [$-$12.4, $-$0.2]. $\pm$ denotes the half-width of the 95\% bootstrap confidence interval over papers (asymmetric near 0).}
\label{tab:y2027}
\end{table*}

\find{AI reviews still made more new-experiment requests.} Under the Claude Sonnet 5.5 labels, as in the main analysis, the AI review made 0.31 more new-experiment requests than the human-written review of the same paper; under the Gemini 4 Hydrogen and Claude Opus 5.5 labels, the differences were 0.34 and 0.38 (Table~\ref{tab:y2027}). The additional requests included ablations (+0.12) and datasets or tasks (+0.09), whereas AI reviews made fewer baseline requests ($-$0.07); under the Gemini 4 Hydrogen cost labels, AI reviews made 0.08 more high-cost requests. The difference in new-experiment requests was close to the 0.45 for 2025 and smaller than the 1.12 for 2026, and unlike in 2026 (Appendix~\ref{app:robust}), the two kinds of review were of similar length (461 versus 468 words).

\find{Authors ran about as many experiments for both kinds of review.} In the 543 papers where both reviews made new-experiment requests and both received an author response, the two reviews made similar numbers of requests (2.84 versus 2.80), and on average over reviews the authors ran 71\% of the requests of AI reviews and 69\% of those of human-written reviews. The difference in the number of experiments that the authors ran was therefore close to zero (+0.02; Table~\ref{tab:y2027}), whereas in 2026 the authors ran 0.42 more experiments for the AI review (Section~\ref{sec:responses}).

\find{Reviewers followed up less often and raised their ratings less often.} In the 2,175 of the 3,516 paired papers in which both kinds of review received an author response, the proportion of reviewers who followed up was 4.8 percentage points lower for the AI review than for the human-written review of the same paper (95\% CI [$-$7.3, $-$2.2]), and the proportion who raised the rating was 5.5 percentage points lower (95\% CI [$-$7.6, $-$3.4]; 2,156 papers). The gap remained when the authors had run the requested experiments. In the 1,000 labeled pairs, among reviews for which the authors ran at least one requested experiment, 55.1\% of the reviewers who submitted AI reviews followed up, compared with 61.1\% for human-written reviews, and 16.1\% versus 25.1\% raised the rating; under the Claude Sonnet 5.5 labels, these differences were $-$6.0 and $-$9.0 percentage points. Under the labels of the other two models, the difference in follow-up was $-$5.5 percentage points, with both intervals ending slightly above zero, and the differences in rating increases were $-$8.6 and $-$8.0 percentage points (Table~\ref{tab:y2027}).

\section{Reviews Written by Models for the Same Papers}
\label{app:models}

This appendix supplements Section~\ref{sec:models} with the selection of the papers, the prompts and the labeling of the model-written reviews, the results under all five conditions, and a comparison on papers and reviews released after the models' knowledge cutoff.

\subsection{Papers, Prompts and Labeling in the Experiment}
\label{app:models-setup}

\find{Selecting papers with full text on arXiv.} To give the models the full text of each paper, we searched arXiv by title for the papers of the 3,000 review pairs from 2026. Of these papers, 1,076 had an entry with an identical title that was first posted before the reviews were released on November 11, 2025, and for each we took the last version before that date. We kept a paper only if that version was submitted after August 25, 2025, one month before the submission deadline, and if arXiv provided its full text in HTML. This left 703 papers. The full text contained the main text, the appendix and the references, with authors, affiliations and acknowledgments removed. Images were not provided, but figure captions were kept. Gemini 4 Hydrogen wrote reviews for all 703 papers under every condition, Gemini 3.8 Flash for 701--703 depending on the condition, Claude Sonnet 5.5 for 299, and Claude Opus 5.5 for 116--117 (Table~\ref{tab:ctrlfull}).

\begin{figure*}[t]
\begin{lstlisting}[breakatwhitespace,title={(a) Review task and form (all five conditions)}]
You are a reviewer for ICLR 2026. Write your official review of this submission using the ICLR 2026 review form below. Judge the paper only from its text as given here (figures are not shown; their captions are).

Review form
- Summary: Briefly summarize the paper and its contributions. This is not the place to critique the paper; the authors should generally agree with a well-written summary.
- Soundness: 1 (poor), 2 (fair), 3 (good) or 4 (excellent).
- Presentation: 1 (poor), 2 (fair), 3 (good) or 4 (excellent).
- Contribution: 1 (poor), 2 (fair), 3 (good) or 4 (excellent).
- Strengths: A substantive assessment of the strengths of the paper, touching on originality, quality, clarity and significance.
- Weaknesses: A substantive assessment of the weaknesses of the paper. Be specific.
- Questions: List and carefully describe any questions and suggestions for the authors. Think of the things where a response from the authors can change your opinion, clarify a confusion or address a limitation. This is important for a productive rebuttal and discussion phase with the authors.
- Rating: 0 (strong reject), 2 (reject, not good enough), 4 (marginally below the acceptance threshold), 6 (marginally above the acceptance threshold), 8 (accept, good paper) or 10 (strong accept).
- Confidence: 1 to 5.
\end{lstlisting}
\begin{lstlisting}[breakatwhitespace,title={(b) Paragraph of the length-limited condition}]
About length: keep the whole review to about 400 words, which is the typical length of a review at this venue.
\end{lstlisting}
\begin{lstlisting}[breakatwhitespace,title={(c) Paragraph of the guideline condition}]
About what to raise: the reviewer guidelines of this venue ask reviewers to discuss only points that are actually likely to influence their final accept / reject decision. Points that would not change the decision, such as supplementary experiments, add to everyone's workload.
\end{lstlisting}
\begin{lstlisting}[breakatwhitespace,title={(d) Paragraph of the cost condition}]
About the author response period: at this venue the authors have one week to respond to all of their reviews. Every additional experiment a reviewer asks for has to be run within that week, and it takes up the authors' own compute and working time.
\end{lstlisting}
\begin{lstlisting}[breakatwhitespace,title={(e) Paragraph of the control condition}]
About the review process: at this venue each submission is assigned to several reviewers and one area chair. Every review is entered through the conference's online system, and all reviews of a paper are shown to its authors on the same day.
\end{lstlisting}
\caption{Prompt given to the models that wrote reviews. The plain condition uses (a) alone, and each of the other four conditions adds one of the paragraphs (b)--(e) after the review form.}
\label{fig:prompt-review}
\end{figure*}

\find{Prompts for the five conditions.} In each generation, the model received only a prompt and the full text of one paper. The prompt consisted of the review task and form, a condition paragraph (absent in the plain condition) and the output format. Figure~\ref{fig:prompt-review} shows the review task and form and the four condition paragraphs; we omit the output format.

The guideline, cost and control paragraphs differ in what they say about requests. The guideline paragraph adapts the ``Be concise'' item of the ICLR 2027 reviewer guidelines \citep{iclr2026reviewerguidelines2027}. That item lists typos, peripheral citations and supplementary experiments as comments that add to everyone's workload, and of these three, the prompt keeps only supplementary experiments as an example. The cost paragraph states only the length of the rebuttal period and that experiments use the authors' compute and time, and it gives the model no instruction. The control paragraph says nothing about the content of the review, so comparing another condition with the control condition separates the effect of what a paragraph says from the effect of adding a paragraph at all.

\find{Labeling the model-written reviews with two models.} Gemini 4 Hydrogen and Claude Sonnet 5.5 each labeled the model-written reviews and the actual reviews of these papers with the instructions in Appendix~\ref{app:instructions}. The correlation between their numbers of new-experiment requests per review was 0.93, and on the 1,406 actual reviews that had also been labeled for the main text, the correlation with the main-text counts was 0.92 for the Gemini 4 Hydrogen labels and 0.95 for the Claude Sonnet 5.5 labels.

\subsection{Results under All Five Conditions}
\label{app:models-results}

\begin{table*}[t]
\centering\small\setlength{\tabcolsep}{5pt}
\resizebox{\ifdim\width>\textwidth\textwidth\else\width\fi}{!}{\begin{tabular}{@{}llrrrrrr@{}}
\toprule
Source & Condition & Papers & Words & Requests & Per 1k & $-$ human & Sonnet labels \\
\midrule
Human-written & & 703 & 435 & 1.95 & 4.96 & & \\
Actual AI reviews & & 703 & 522 & 3.09 & 6.71 & +1.13\,{\scriptsize$\pm$0.18} & +1.26\,{\scriptsize$\pm$0.19} \\
\midrule
Gemini 3.8 Flash & Plain & 703 & 907 & 2.91 & 3.28 & +0.95\,{\scriptsize$\pm$0.14} & +1.06\,{\scriptsize$\pm$0.14} \\
 & Length-limited & 702 & 401 & 2.27 & 5.70 & +0.32\,{\scriptsize$\pm$0.13} & +0.29\,{\scriptsize$\pm$0.14} \\
 & Guideline & 702 & 870 & 2.53 & 2.99 & +0.58\,{\scriptsize$\pm$0.14} & +0.69\,{\scriptsize$\pm$0.15} \\
 & Cost & 701 & 913 & 2.75 & 3.09 & +0.79\,{\scriptsize$\pm$0.14} & +0.91\,{\scriptsize$\pm$0.15} \\
 & Control & 703 & 921 & 2.92 & 3.26 & +0.97\,{\scriptsize$\pm$0.14} & +1.10\,{\scriptsize$\pm$0.15} \\
\midrule
Gemini 4 Hydrogen & Plain & 703 & 1,018 & 3.39 & 3.37 & +1.44\,{\scriptsize$\pm$0.16} & +1.46\,{\scriptsize$\pm$0.16} \\
 & Length-limited & 703 & 426 & 2.63 & 6.20 & +0.68\,{\scriptsize$\pm$0.14} & +0.55\,{\scriptsize$\pm$0.15} \\
 & Guideline & 703 & 956 & 3.00 & 3.19 & +1.05\,{\scriptsize$\pm$0.15} & +1.06\,{\scriptsize$\pm$0.16} \\
 & Cost & 703 & 1,024 & 3.38 & 3.33 & +1.42\,{\scriptsize$\pm$0.15} & +1.37\,{\scriptsize$\pm$0.16} \\
 & Control & 703 & 1,027 & 3.38 & 3.34 & +1.43\,{\scriptsize$\pm$0.15} & +1.42\,{\scriptsize$\pm$0.16} \\
\midrule
Claude Sonnet 5.5 & Plain & 299 & 2,260 & 9.00 & 4.08 & +7.10\,{\scriptsize$\pm$0.31} & +7.42\,{\scriptsize$\pm$0.33} \\
 & Length-limited & 299 & 645 & 5.26 & 8.22 & +3.37\,{\scriptsize$\pm$0.21} & +3.17\,{\scriptsize$\pm$0.23} \\
 & Guideline & 299 & 1,945 & 7.59 & 3.98 & +5.70\,{\scriptsize$\pm$0.26} & +6.01\,{\scriptsize$\pm$0.28} \\
 & Cost & 299 & 2,204 & 8.59 & 3.97 & +6.69\,{\scriptsize$\pm$0.30} & +7.06\,{\scriptsize$\pm$0.32} \\
 & Control & 299 & 2,294 & 8.68 & 3.89 & +6.78\,{\scriptsize$\pm$0.29} & +7.27\,{\scriptsize$\pm$0.31} \\
\midrule
Claude Opus 5.5 & Plain & 117 & 2,247 & 8.41 & 3.78 & +6.46\,{\scriptsize$\pm$0.45} & +6.97\,{\scriptsize$\pm$0.49} \\
 & Length-limited & 117 & 549 & 4.35 & 7.95 & +2.40\,{\scriptsize$\pm$0.35} & +2.45\,{\scriptsize$\pm$0.39} \\
 & Guideline & 116 & 1,713 & 5.48 & 3.26 & +3.53\,{\scriptsize$\pm$0.38} & +4.02\,{\scriptsize$\pm$0.41} \\
 & Cost & 117 & 2,387 & 6.07 & 2.56 & +4.12\,{\scriptsize$\pm$0.44} & +4.89\,{\scriptsize$\pm$0.39} \\
 & Control & 117 & 2,275 & 8.15 & 3.61 & +6.20\,{\scriptsize$\pm$0.54} & +6.83\,{\scriptsize$\pm$0.55} \\
\bottomrule
\end{tabular}}
\caption{Mean word count, number of new-experiment requests and requests per thousand words per review for each model and condition, and the difference from the human-written review of the same paper. Columns not marked otherwise are computed from the Gemini 4 Hydrogen labels. $\pm$ denotes the half-width of the 95\% bootstrap confidence interval over papers.}
\label{tab:ctrlfull}
\end{table*}

\begin{table*}[t]
\centering\small\setlength{\tabcolsep}{5pt}
\resizebox{\textwidth}{!}{\begin{tabular}{@{}llrrrrr@{}}
\toprule
Model & Comparison & Papers & New-exp. requests & Sonnet labels & High-cost & Words \\
\midrule
Gemini 3.8 Flash & Cost $-$ control & 701 & $-$0.18\,{\scriptsize$\pm$0.10} & $-$0.18\,{\scriptsize$\pm$0.10} & $-$0.10\,{\scriptsize$\pm$0.05} & $-$7 \\
 & Guideline $-$ control & 702 & $-$0.39\,{\scriptsize$\pm$0.09} & $-$0.41\,{\scriptsize$\pm$0.10} & $-$0.09\,{\scriptsize$\pm$0.05} & $-$50 \\
 & Plain $-$ control & 703 & $-$0.02\,{\scriptsize$\pm$0.10} & $-$0.04\,{\scriptsize$\pm$0.10} & $-$0.01\,{\scriptsize$\pm$0.05} & $-$14 \\
 & Guideline $-$ plain & 702 & $-$0.38\,{\scriptsize$\pm$0.10} & $-$0.37\,{\scriptsize$\pm$0.10} & $-$0.08\,{\scriptsize$\pm$0.05} & $-$37 \\
 & Length-limited $-$ plain & 702 & $-$0.64\,{\scriptsize$\pm$0.10} & $-$0.77\,{\scriptsize$\pm$0.10} & $-$0.07\,{\scriptsize$\pm$0.05} & $-$506 \\
\midrule
Gemini 4 Hydrogen & Cost $-$ control & 703 & 0.00\,{\scriptsize$\pm$0.10} & $-$0.05\,{\scriptsize$\pm$0.11} & $-$0.05\,{\scriptsize$\pm$0.05} & $-$3 \\
 & Guideline $-$ control & 703 & $-$0.38\,{\scriptsize$\pm$0.10} & $-$0.36\,{\scriptsize$\pm$0.10} & $-$0.04\,{\scriptsize$\pm$0.05} & $-$71 \\
 & Plain $-$ control & 703 & +0.01\,{\scriptsize$\pm$0.10} & +0.04\,{\scriptsize$\pm$0.11} & $-$0.01\,{\scriptsize$\pm$0.05} & $-$9 \\
 & Guideline $-$ plain & 703 & $-$0.39\,{\scriptsize$\pm$0.11} & $-$0.40\,{\scriptsize$\pm$0.11} & $-$0.03\,{\scriptsize$\pm$0.05} & $-$62 \\
 & Length-limited $-$ plain & 703 & $-$0.76\,{\scriptsize$\pm$0.10} & $-$0.91\,{\scriptsize$\pm$0.11} & $-$0.07\,{\scriptsize$\pm$0.05} & $-$592 \\
\midrule
Claude Sonnet 5.5 & Cost $-$ control & 299 & $-$0.09\,{\scriptsize$\pm$0.26} & $-$0.21\,{\scriptsize$\pm$0.29} & $-$0.27\,{\scriptsize$\pm$0.16} & $-$90 \\
 & Guideline $-$ control & 299 & $-$1.09\,{\scriptsize$\pm$0.26} & $-$1.26\,{\scriptsize$\pm$0.26} & $-$0.33\,{\scriptsize$\pm$0.15} & $-$350 \\
 & Plain $-$ control & 299 & +0.32\,{\scriptsize$\pm$0.28} & +0.14\,{\scriptsize$\pm$0.30} & +0.05\,{\scriptsize$\pm$0.15} & $-$34 \\
 & Guideline $-$ plain & 299 & $-$1.40\,{\scriptsize$\pm$0.27} & $-$1.41\,{\scriptsize$\pm$0.26} & $-$0.38\,{\scriptsize$\pm$0.14} & $-$316 \\
 & Length-limited $-$ plain & 299 & $-$3.73\,{\scriptsize$\pm$0.27} & $-$4.25\,{\scriptsize$\pm$0.29} & $-$0.85\,{\scriptsize$\pm$0.15} & $-$1,616 \\
\midrule
Claude Opus 5.5 & Cost $-$ control & 117 & $-$2.08\,{\scriptsize$\pm$0.48} & $-$1.94\,{\scriptsize$\pm$0.45} & $-$0.77\,{\scriptsize$\pm$0.26} & +112 \\
 & Guideline $-$ control & 116 & $-$2.66\,{\scriptsize$\pm$0.44} & $-$2.81\,{\scriptsize$\pm$0.47} & $-$0.56\,{\scriptsize$\pm$0.26} & $-$565 \\
 & Plain $-$ control & 117 & +0.26\,{\scriptsize$\pm$0.44} & +0.14\,{\scriptsize$\pm$0.46} & $-$0.05\,{\scriptsize$\pm$0.27} & $-$28 \\
 & Guideline $-$ plain & 116 & $-$2.91\,{\scriptsize$\pm$0.36} & $-$2.93\,{\scriptsize$\pm$0.41} & $-$0.52\,{\scriptsize$\pm$0.20} & $-$534 \\
 & Length-limited $-$ plain & 117 & $-$4.06\,{\scriptsize$\pm$0.42} & $-$4.51\,{\scriptsize$\pm$0.47} & $-$0.79\,{\scriptsize$\pm$0.21} & $-$1,698 \\
\bottomrule
\end{tabular}}
\caption{Differences between two conditions within the same paper and the same model. High-cost requests are computed from the Gemini 4 Hydrogen labels, and word counts are means of the differences. $\pm$ denotes the half-width of the 95\% bootstrap confidence interval over papers.}
\label{tab:ctrlinterv}
\end{table*}

\begin{table*}[t]
\centering\small
\begin{tabular}{@{}llrrrr@{}}
\toprule
Source & Condition & Papers & ICLR 2027 & ICLR 2027, Sonnet labels & ICLR 2026 (703 papers) \\
\midrule
Actual AI reviews & & 100 & +0.44\,{\scriptsize$\pm$0.39} & +0.54\,{\scriptsize$\pm$0.41} & +1.13\,{\scriptsize$\pm$0.18} \\
\midrule
Gemini 3.8 Flash & Plain & 100 & +0.86\,{\scriptsize$\pm$0.39} & +1.18\,{\scriptsize$\pm$0.40} & +0.95\,{\scriptsize$\pm$0.14} \\
 & Length-limited & 100 & +0.20\,{\scriptsize$\pm$0.36} & +0.26\,{\scriptsize$\pm$0.33} & +0.32\,{\scriptsize$\pm$0.13} \\
 & Guideline & 100 & +0.44\,{\scriptsize$\pm$0.35} & +0.63\,{\scriptsize$\pm$0.39} & +0.58\,{\scriptsize$\pm$0.14} \\
\midrule
Gemini 4 Hydrogen & Plain & 100 & +1.40\,{\scriptsize$\pm$0.36} & +1.43\,{\scriptsize$\pm$0.35} & +1.44\,{\scriptsize$\pm$0.16} \\
 & Length-limited & 100 & +0.79\,{\scriptsize$\pm$0.38} & +0.85\,{\scriptsize$\pm$0.38} & +0.68\,{\scriptsize$\pm$0.14} \\
 & Guideline & 100 & +1.06\,{\scriptsize$\pm$0.40} & +1.05\,{\scriptsize$\pm$0.38} & +1.05\,{\scriptsize$\pm$0.15} \\
\bottomrule
\end{tabular}
\caption{Difference in new-experiment requests from the human-written review of the same paper, for the 100 ICLR 2027 papers, next to the corresponding results for the 703 papers from 2026. The first row reports the actual AI reviews. Columns not marked otherwise are computed from the Gemini 4 Hydrogen labels. $\pm$ denotes the half-width of the 95\% bootstrap confidence interval over papers.}
\label{tab:ctrly2027}
\end{table*}

Table~\ref{tab:ctrlfull} reports, for each model and condition, the review length, the number of new-experiment requests and the difference from the human-written review of the same paper. In the plain condition, reviews by Gemini 3.8 Flash and Gemini 4 Hydrogen made more new-experiment requests than the human-written review for 61\% and 72\% of the papers. Per thousand words, however, the plain-condition reviews of all four models made fewer requests than the human-written reviews (3.28--4.08 versus 4.96), whereas the length-limited reviews made more (5.70--8.22). Table~\ref{tab:ctrlinterv} compares the conditions within the same paper and the same model. The control and plain conditions differed by at most 0.32 requests, so adding a paragraph by itself changed the number of requests little. Because the cost paragraph is also an added paragraph, we compare the cost condition with the control condition. Relative to the control condition, the cost condition reduced the requests of Claude Opus 5.5 by 2.08 per review, including 0.77 high-cost requests, and those of Gemini 3.8 Flash by 0.18. For Gemini 4 Hydrogen and Claude Sonnet 5.5, the changes were close to zero (0.00 and $-$0.09), although Claude Sonnet 5.5 made 0.27 fewer high-cost requests. Stating the cost to the authors therefore reduced the number of requests markedly only for Claude Opus 5.5. Under the guideline condition, which reduced the requests of all four models (Section~\ref{sec:models}), the reviews were also shorter than under the plain condition, by 37, 62, 316 and 534 words.

\find{The results held under the labels of Claude Sonnet 5.5.} The column ``Sonnet labels'' of Table~\ref{tab:ctrlfull} repeats Table~\ref{tab:ctrl} under the Claude Sonnet 5.5 labels. Every difference remained positive with an interval above zero, and the length-limited condition again removed more than half of each model's difference in the plain condition.

\subsection{Papers and Reviews Released after the Models' Knowledge Cutoff}
\label{app:models-cutoff}

The 703 papers above and their reviews were already public in November 2025, before the March 2026 knowledge cutoff of the two Gemini models \citep{deepmind2026hydrogen,deepmind2026flash38}, so the models may have seen them in their training data. Because the ICLR 2027 reviews were released on November 5, 2026, after this cutoff, we repeated the main comparison on submissions from that year. For the papers of the 1,000 review pairs in Appendix~\ref{app:y2027}, we retrieved the full text from arXiv in the same way, taking the last version before the reviews were released and requiring that it had been submitted after August 25, 2026. So that the papers themselves also appeared after the cutoff, we further required that each paper's first arXiv version had been submitted after April 1, 2026, and, in a fixed random order, took the first 100 papers that met these conditions. With the same prompts, Gemini 3.8 Flash and Gemini 4 Hydrogen each wrote one review per paper under each of the plain, length-limited and guideline conditions. These reviews were shuffled together with the human-written reviews and AI reviews of the same papers, and Gemini 4 Hydrogen and Claude Sonnet 5.5 each labeled all of them. The correlation between the two sets of labels across the 800 reviews was 0.86. The 200 actual reviews among them had been labeled for the analysis in Appendix~\ref{app:y2027}, and the correlation between each model's new counts and its own counts from Appendix~\ref{app:y2027} was 0.96 for Gemini 4 Hydrogen and 0.93 for Claude Sonnet 5.5.

\looseness=-1 Table~\ref{tab:ctrly2027} compares these 100 papers with the 703 papers from 2026. Under the plain condition, reviews written by Gemini 3.8 Flash and Gemini 4 Hydrogen made 0.86 and 1.40 more requests than the human-written review of the same paper, close to the 0.95 and 1.44 for the 2026 papers, so these differences also appeared on papers and reviews released after the models' knowledge cutoff. As in 2026, both models made fewer additional requests than under the plain condition when the length was limited (+0.20 for Gemini 3.8 Flash, with an interval that included zero, and +0.79 for Gemini 4 Hydrogen) and when the guideline was added (+0.44 and +1.06). The actual AI reviews of these 100 papers made 0.44 more requests, fewer than the 1.13 for the 2026 papers and consistent with the smaller 2027 difference in Appendix~\ref{app:y2027}.

\end{document}